\documentclass[11pt,a4paper]{article}
\usepackage[margin=1in]{geometry}
\usepackage{graphicx}
\graphicspath{{figures/}}
\usepackage[T1]{fontenc}
\usepackage[utf8]{inputenc}
\usepackage{lmodern}
\usepackage{microtype}
\usepackage{amsmath,amssymb}
\usepackage{amsthm}
\usepackage[round,authoryear]{natbib}
\usepackage{booktabs}
\usepackage{needspace}
\usepackage{etoolbox}
\usepackage{enumitem}
\usepackage{xcolor}
\usepackage{placeins}
\usepackage[caption=false,font=small]{subfig}
\usepackage{tikz}
\usetikzlibrary{arrows.meta,calc}
\usepackage{xurl}
\usepackage{hyperref}
\apptocmd{\thebibliography}{\interlinepenalty=10000\relax}{}{}
\hypersetup{colorlinks=true,linkcolor=blue,citecolor=blue,urlcolor=blue}
\setlist{nosep,leftmargin=*}
\numberwithin{equation}{section}
\newtheorem{theorem}{Theorem}[section]
\newtheorem{lemma}[theorem]{Lemma}
\newtheorem{proposition}[theorem]{Proposition}
\newtheorem{corollary}[theorem]{Corollary}
\theoremstyle{definition}
\newtheorem{example}{Example}[section]
\newtheorem{assumption}{Assumption}[section]
\newtheorem{remark}{Remark}[section]
\theoremstyle{plain}
\newenvironment{keywords}{\par\smallskip\noindent\small\textbf{Keywords: }\ignorespaces}{\par}
\makeatletter
\renewcommand{\@maketitle}{%
  \begin{center}
    {\LARGE\bfseries \@title\par}
    \vspace{1.2em}
    \@author
  \end{center}
  \vspace{.4em}}
\makeatother
\title{Tabular Foundation Models for Regression:\\[3pt] A Statistical Analysis of Comparative Prediction Risk}
\newcommand{\authorblock}{%
  {\large\bfseries Jin Su}\par\smallskip
  {\small Department of Applied Mathematics\\
  The Hong Kong Polytechnic University, Hong Kong, China\\
  \href{mailto:jin2930.su@polyu.edu.hk}{jin2930.su@polyu.edu.hk}\par}
  \vspace{.8em}
  {\large\bfseries Jian Huang\thanks{Corresponding author.}}\par\smallskip
  {\small Department of Data Science and Artificial Intelligence,\\
  and Department of Applied Mathematics\\
  The Hong Kong Polytechnic University, Hong Kong, China\\
  \href{mailto:j.huang@polyu.edu.hk}{j.huang@polyu.edu.hk}\par}}
\author{\authorblock}
\date{}
\begin{document}
\maketitle

\begin{abstract}
Tabular foundation models based on in-context learning are pretrained across tasks and take an observed sample as context to predict at new query points without parameter updates. Their competitive performance in recent benchmarks raises the question of when such pretrained predictors achieve smaller prediction risk than conventional regression estimators. Focusing on prior-data fitted networks, we compare their mean squared prediction error, averaged over deployment tasks, with that of both specific estimators and entire competing function classes. This comparison centers on the deployment posterior predictive mean, contrasting a competitor's approximation and estimation errors with the pretrained predictor's implementation error and prior-mismatch error. In Gaussian linear, Gaussian process, and smooth nonparametric regression, we characterize when pretrained predictors outperform specific estimators, establish approximation lower bounds for restricted function classes, and derive finite-pretraining conditions for uniformly smaller risk. Across these three settings, numerical studies show that the relative performance of pretrained models and conventional estimators varies with context size. Experiments with matched and misspecified priors illustrate how implementation error and prior mismatch affect prediction risk.
\end{abstract}

\section{Introduction}
Conventional regression methods estimate a prediction rule from an observed sample of covariate--response pairs, typically by minimizing an empirical or regularized risk over a chosen function class, as in penalized linear or kernel regression \citep{Hoerl1970Ridge,Wahba1990Spline}, tree ensembles \citep{Breiman2001RandomForests,Friedman2001GradientBoosting}, and neural networks \citep{Borisov2024Survey,Gorishniy2025TabM}. Recent tabular foundation models (TFMs), notably prior-data fitted networks (PFNs) \citep{Mueller2022Bayesian} such as TabPFN-v2 \citep{Hollmann2025TabPFN} and TabICLv2 \citep{Qu2026TabICLv2}, instead rely on offline pretraining across tasks and use in-context learning to map the observed \emph{context} sample and a new \emph{query} point directly to a prediction without task-specific parameter fitting. Their competitive performance in benchmarks such as TabArena \citep{Erickson2025TabArena}\footnote{\href{https://huggingface.co/spaces/TabArena/leaderboard}{TabArena leaderboard} (continuously updated).} raises a statistical question: \emph{when does a pretrained predictor achieve smaller prediction risk than conventional regression estimators, and what determines the size of the advantage?}

Theoretical work on PFNs examines bias and variance \citep{Nagler2023StatPFN} as well as amortization error \citep{Hulskamp2026Amortize}. Related work links in-context learning to implicit Bayesian inference \citep{Xie2022ImplicitBayes} and studies multitask stability and generalization \citep{Li2023TransformersAlgorithms} as well as information-theoretic risk bounds \citep{Jeon2024InfoTheoreticICL}. For in-context regression with transformers, one line of work analyzes simple function classes \citep{Garg2022WhatCan}, in-context gradient descent in linear models \citep{Ahn2023Preconditioned,Akyurek2023WhatLearning,vonOswald2023Transformers,Mahankali2024OneStep}, and linear-regression training dynamics, risk and task-complexity bounds, and high-dimensional asymptotics \citep{Bai2023Statisticians,Wu2024PretrainingTasks,Zhang2024LinearICL,Lu2025AsymptoticICL}. Beyond linear models, further studies examine representation-based nonlinear regression \citep{Guo2024Representations}, nonlinear functional gradient descent \citep{Cheng2024FunctionalGD}, Gaussian process (GP) posterior approximation \citep{Kang2026Posterior}, and nonparametric minimax rates and adaptivity \citep{Kim2024MinimaxICL,Ching2026EfficientICL,Ma2026Adaptivity}. For conventional estimators, classical theory establishes consistency \citep{Scornet2015Consistency}, minimax convergence rates \citep{Stone1982Optimal,SchmidtHieber2020Regression}, and approximation or adaptive risk bounds for piecewise-constant partitions and decision trees \citep{Binev2005Universal,Chatterjee2021Trees} and ReLU networks \citep{Safran2017DepthWidth,Yarotsky2017ErrorBounds}. However, separate error bounds or asymptotic rates for pretrained predictors and conventional estimators cannot determine which achieves smaller risk at a given sample size as competitor capacity, implementation error, and prior mismatch vary.

In this paper, we focus on PFNs, which pretrain on synthetic tasks from a prior to approximate the posterior predictive distribution. To study when TFMs outperform conventional estimators, we compare their prediction risk across tasks drawn from a deployment distribution, using the deployment posterior predictive mean as a common benchmark. Relative to this posterior mean, their risk difference reduces to a difference of excess risks. We establish three main results:
\begin{enumerate}
	\item \textbf{Comparative risk decomposition.}
	We decompose a conventional estimator's excess risk into function-class approximation error and finite-sample estimation error, and characterize a TFM's excess risk via implementation error around its pretraining posterior mean and prior mismatch. When a competing class contains the deployment posterior mean, approximation error vanishes; no TFM outperforms the class uniformly, and comparisons depend on a specific estimator's estimation error. When approximation error is positive, a TFM whose excess risk falls below it attains uniformly smaller risk over the class, whereas a weaker condition suffices to outperform a specific estimator.

	\item \textbf{Risk comparisons across regression models.}
	In Gaussian linear regression, we derive exact risk comparisons with ordinary least squares, ridge regression, and axis-aligned piecewise-constant predictors (covering bounded-size trees and tree ensembles), and analyze implementation error in linear in-context learning. We extend this analysis to GP regression, comparing against kernel ridge regression and deriving approximation lower bounds over piecewise-constant predictors along with depth and pretraining-episode conditions for transformers to achieve uniformly smaller risk. Over smooth H\"older classes, analogous lower bounds hold for both piecewise-constant predictors and fixed-architecture ReLU networks, paired with corresponding width and pretraining-episode conditions. Across all three models, we quantify prior-mismatch error and characterize when conventional estimators outperform TFMs.

	\item \textbf{Numerical studies under known deployment distributions.}
	In Gaussian linear, GP, and smooth nonparametric regression, we compare frozen TabPFN-v2 and TabICLv2 with cross-validated conventional estimators. Their relative performance varies across regression models and context sizes. We also compare the excess risks of predictors under matched and misspecified priors with those of fitted estimators and with function-class approximation bounds, illustrating the effects of implementation error and prior mismatch.
\end{enumerate}

The remainder of the paper is organized as follows.  Sections~\ref{sec:tfm-overview}--\ref{sec:comparative-risk} define the prediction rules, errors, and risk benchmarks. Sections~\ref{sec:gaussian-linear}--\ref{sec:constructive-risk} develop Gaussian linear and nonparametric comparisons. Section~\ref{sec:numerical-experiments} presents numerical studies, and Section~\ref{sec:risk-summary} concludes.

\paragraph{Notation.}
Let $\mathbb Z_{\ge 0}=\{0,1,2,\ldots\}$; for $z\in\mathbb R$, $z_+=\max\{z,0\}$, and $\lfloor z\rfloor,\lceil z\rceil$ denote its floor and ceiling. Write $\mathbf 1\{\cdot\}$ for the indicator function, $|S|$ for the cardinality of a finite set $S$, and $|I|$ for the length of an interval $I\subset\mathbb R$. For vectors, $\|\cdot\|_p$ denotes the $\ell_p$ norm. For matrices, $I_d$ is the $d\times d$ identity, $\operatorname{diag}(\cdot)$ a diagonal matrix, $\|\cdot\|_2$ and $\|\cdot\|_F$ the spectral and Frobenius norms, and $\operatorname{tr}(\cdot)$ the trace; for symmetric $A,B$, $A\succ B$ ($A\succeq B$, and analogously $\prec,\preceq$) means $A-B$ is positive (semi-)definite. On $[0,1]^d$, $C([0,1]^d)$ and $C^m([0,1]^d)$ denote continuous and $m$-times continuously differentiable functions; for a measure $\mu$, $\|g\|_{L^2(\mu)}=(\int g^2\,\mathrm d\mu)^{1/2}$ ($\|g\|_{L^2([0,1]^d)}$ under Lebesgue measure) and $\|g\|_\infty=\sup_x|g(x)|$. Write $P^{\otimes n}$ for the $n$-fold product law, $\operatorname{supp}(\cdot)$ for measure support, $\operatorname{KL}(\cdot\,\|\,\cdot)$ for Kullback--Leibler divergence, and $N_d(\mu,\Sigma)$ ($N(\mu,\sigma^2)$ when $d=1$) and $\mathrm{Unif}(A)$ for Gaussian and uniform laws. Finally, $a=O(b)$ and $a=o(b)$ mean $|a|/b$ remains bounded or vanishes in the relevant limit, $a\asymp b$ means $a=O(b)$ and $b=O(a)$, and $\widetilde O(\cdot)$ suppresses polylogarithmic factors.

\section{TFM Prediction Rules and Sources of Error}\label{sec:tfm-overview}
Given a context sample $D_n=\{(X_i,Y_i)\}_{i=1}^n\subset\mathbb R^d\times\mathbb R$ ($n\ge 1$) and a query point $x\in\mathbb R^d$, a TFM with parameters $\theta$ maps $(D_n,x)$ directly to a predictive distribution and, when the first absolute moment is finite, its predictive mean:
\begin{equation}\label{eq:regression-predictive-definitions}
	Q_{\theta,n}(\cdot\mid x,D_n),\qquad
	\widehat m_{\theta,n}(x;D_n)=\int y\,Q_{\theta,n}(\mathrm dy\mid x,D_n).
\end{equation}
We next introduce the pretraining and deployment targets and the error decomposition.

\subsection[Pretraining Prior and Posterior Target]{Pretraining Prior and Posterior Target}

\begin{figure}[t]
	\centering
	\resizebox{\linewidth}{!}{%
\begin{tikzpicture}[font=\sffamily\fontsize{8.5}{10}\selectfont,
 box/.style={draw=teal!65!black,fill=teal!4,rounded corners=3pt,align=center,inner sep=4.5pt},
 lossbox/.style={box,draw=orange!65!black,fill=orange!4},
 flow/.style={-{Stealth[length=2.2mm]},thick,teal!70!black},
 learn/.style={-{Stealth[length=2.2mm]},thick,orange!85!black},
 note/.style={align=center,font=\sffamily\fontsize{8.0}{9.6}\selectfont,text=black!60}]
\path[use as bounding box] (-.15,0.88) rectangle (14.95,-7.38);

\node[anchor=west,font=\sffamily\fontsize{10.5}{12.5}\selectfont\bfseries,text=orange!80!black] at (0,.55)
 {A\quad Pretraining across episodes $e=1,\ldots,N_{\mathrm{ep}}$ ($P^{(e)}\sim\Pi$)};

\node[box,text width=3.75cm,minimum height=.98cm] (data1) at (2.00,-.55)
 {\textbf{Episode $1$} ($P^{(1)}\sim\Pi$)\\[2pt]$D_{n_1}^{(1)}$,\; $X^{(1)}$};
\node[lossbox,text width=4.05cm,minimum height=.98cm] (loss1) at (12.25,-.55)
 {\textbf{Query loss $\ell_1(\theta)$}\\[2pt]Evaluated at response $Y^{(1)}$};

\node[box,text width=3.75cm,minimum height=.98cm] (data2) at (2.00,-2.18)
 {\textbf{Episode $N_{\mathrm{ep}}$} ($P^{(N_{\mathrm{ep}})}\sim\Pi$)\\[2pt]$D_{n_{N_{\mathrm{ep}}}}^{(N_{\mathrm{ep}})}$,\; $X^{(N_{\mathrm{ep}})}$};
\node[lossbox,text width=4.05cm,minimum height=.98cm] (loss2) at (12.25,-2.18)
 {\textbf{Query loss $\ell_{N_{\mathrm{ep}}}(\theta)$}\\[2pt]Evaluated at response $Y^{(N_{\mathrm{ep}})}$};

\node[font=\fontsize{8.5}{8.5}\selectfont,text=black!55] at ($(data1.south)!0.42!(data2.north)$) {$\vdots$};
\node[font=\fontsize{8.5}{8.5}\selectfont,text=black!55] at ($(loss1.south)!0.42!(loss2.north)$) {$\vdots$};

\node[box,text width=3.20cm,minimum height=2.61cm] (net) at (7.12,-1.365) {};
\node[align=center,font=\sffamily\fontsize{9}{11}\selectfont\bfseries] at (7.12,-.38) {Shared TFM ($\theta$)};
\begin{scope}[shift={(7.12,-1.13)}]
\foreach \xx in {-.75,0} \foreach \yy in {-.36,0,.36} \foreach \zz in {-.36,0,.36}
 \draw[teal!30] (\xx,\yy)--(\xx+.75,\zz);
\foreach \xx in {-.75,0,.75} \foreach \yy in {-.36,0,.36}
 \filldraw[draw=teal!70!black,fill=white] (\xx,\yy) circle (.075);
\end{scope}
\node[align=center] at (7.12,-2.10) {$Q_{\theta,n_e}(\cdot\mid X^{(e)},D_{n_e}^{(e)})$};

\foreach \j/\yy in {1/-.55,2/-2.18} {
 \draw[flow] (data\j.east)--(net.west|-{0,\yy});
 \draw[flow] (net.east|-{0,\yy})--(loss\j.west);
}

\node[lossbox,text width=4.05cm,inner sep=4.5pt] (avg) at (12.25,-3.34)
 {$\widehat{\mathcal L}_{N_{\mathrm{ep}}}(\theta)=\frac{1}{N_{\mathrm{ep}}}\sum_{e=1}^{N_{\mathrm{ep}}}\ell_e(\theta)$};
\draw[learn,rounded corners] (loss1.east)--(14.80,-.55)|-(avg.east);
\draw[orange!85!black,thick] (loss2.east)--(14.80,-2.18);
\draw[learn,rounded corners] (avg.west)--(7.12,-3.34)--(net.south);
\node[note,text=orange!85!black] at (8.45,-3.65) {Minimize over $\theta$};

\draw[black!20] (0,-4.34)--(14.80,-4.34);
\node[anchor=west,font=\sffamily\fontsize{10.5}{12.5}\selectfont\bfseries,text=teal!70!black] at (0,-4.78)
 {B\quad Deployment: in-context prediction with fixed parameters $\theta$};

\node[box,text width=3.75cm,minimum height=1.42cm] (new) at (2.00,-6.52)
 {\textbf{Deployment} ($P\sim\mathcal T$)\\[3pt]Context $D_n$,\; query $x$};
\node[box,text width=3.20cm,minimum height=1.42cm] (frozen) at (7.12,-6.52)
 {\textbf{Pretrained TFM}\\[3pt]Fixed parameters $\theta$};
\node[box,text width=4.05cm,minimum height=1.42cm] (out) at (12.25,-6.52)
 {\textbf{Prediction}\\[2pt]$Q_{\theta,n}(\cdot\mid x,D_n)$,\; $\widehat m_{\theta,n}(x;D_n)$\\[2pt]
 {\fontsize{7.8}{9}\selectfont\color{black!60}Target $m_{\Pi,n}$;\; benchmark $m_{\mathcal T,n}$}};
\draw[flow] (new.east)--(frozen.west);
\draw[flow] (frozen.east)--(out.west);

\draw[-{Stealth[length=2mm]},dashed,thick,black!55,rounded corners]
 ([xshift=-1.10cm]net.south)--(6.02,-4.06)--(14.80,-4.06)--(14.80,-5.34)--(7.12,-5.34)--(frozen.north);
\node[note,fill=white,inner sep=2.5pt] at (10.96,-5.34) {Save checkpoint $\theta$ after pretraining};
\end{tikzpicture}
}
	\caption{TFM pretraining across synthetic episodes from $\Pi$ (A) and in-context prediction at deployment under $\mathcal T$ (B).}
	\label{fig:tfm-pretraining-in-context}
\end{figure}
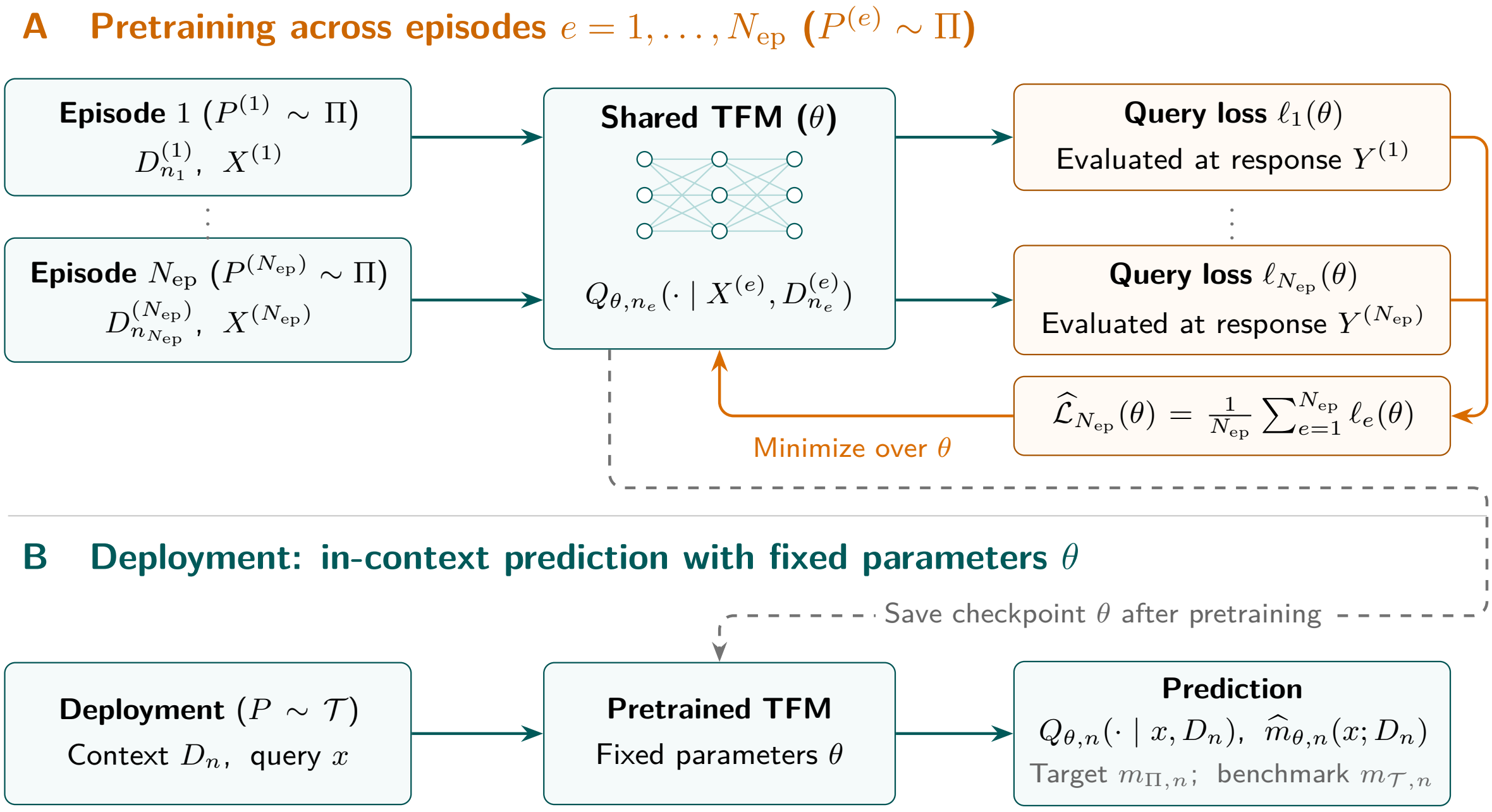

Pretraining uses $N_{\mathrm{ep}}$ independent synthetic episodes drawn from a task prior $\Pi$. In each episode $e=1,\ldots,N_{\mathrm{ep}}$, one draws a regression task $P^{(e)}\sim\Pi$ and, conditional on $P^{(e)}$, generates an i.i.d.\ context sample $D_{n_e}^{(e)}$ of size $n_e\ge 1$ together with an independent query pair $(X^{(e)},Y^{(e)})\sim P^{(e)}$. The parameters $\theta$ are fitted by minimizing the empirical loss
\begin{equation}\label{eq:empirical-pretraining-loss}
\widehat{\mathcal L}_{N_{\mathrm{ep}}}(\theta)
=\frac{1}{N_{\mathrm{ep}}}\sum_{e=1}^{N_{\mathrm{ep}}}\ell\!\left(Q_{\theta,n_e}(\cdot\mid X^{(e)},D_{n_e}^{(e)}),\,Y^{(e)}\right),
\end{equation}
	where $\ell$ is a loss function such as negative log-likelihood or squared-error loss. Across episodes, the context sizes $\{n_e\}_{e=1}^{N_{\mathrm{ep}}}$ are either fixed or sampled over a bounded range independently of the tasks so that a single model accommodates varying sample sizes (Figure~\ref{fig:tfm-pretraining-in-context}). Throughout, we assume that the pretraining episodes and any algorithmic randomness are jointly independent of the deployment task and data.

For a task $P\sim\Pi$ with an i.i.d.\ context sample $D_n$ and an independent query $(X,Y)$ drawn from $P$, conditioning on $(D_n,X=x)$ yields the task posterior $\Pi(\mathrm dP\mid D_n,x)$ and posterior predictive distribution $\int P(\cdot\mid x)\,\Pi(\mathrm dP\mid D_n,x)$, where $P(\cdot\mid x)$ is the conditional law of $Y$ given $X=x$ under $P$. Under standard regularity conditions, negative log-likelihood targets the posterior predictive distribution, and squared-error loss targets its mean,
	\[
		m_{\Pi,n}(x;D_n)
		=\mathbb E_{\Pi}[Y\mid D_n,X=x]
		=\int m_P(x)\,\Pi(\mathrm dP\mid D_n,x),
	\]
	where $m_P(x)=\mathbb E_P[Y\mid X=x]$ is the regression function under $P$. The discrepancy between $\widehat m_{\theta,n}$ and $m_{\Pi,n}$ depends on $N_{\mathrm{ep}}$, the pretraining context sizes $\{n_e\}$, and model capacity.

\subsection[Deployment, Predictive Means, and Error Decomposition]{Deployment, Predictive Means, and Error Decomposition}
	Let $\mathcal T$ denote the deployment task distribution. At deployment, a task $P\sim\mathcal T$ is drawn first, and conditional on $P$, an i.i.d.\ context sample $D_n=\{(X_i,Y_i)\}_{i=1}^n\sim P^{\otimes n}$ and an independent query pair $(X,Y)\sim P$ are generated. We write $\mathbb E_{\mathcal T}$ for expectation under this task-averaged deployment law and assume $\mathbb E_P[|Y|]<\infty$ for each task $P$ and $\mathbb E_{\mathcal T}[Y^2]<\infty$.
	
	Conditioning on $(D_n,X=x)$ under $\mathcal T$ defines the deployment posterior mean $m_{\mathcal T,n}$, listed below alongside the pretraining target $m_{\Pi,n}$ and the implemented mean $\widehat m_{\theta,n}$ from~\eqref{eq:regression-predictive-definitions}:
	\begin{align}
		\text{Pretraining }(\Pi):\,
		m_{\Pi,n}(x;D_n) &= \mathbb E_{\Pi}[Y\mid D_n,X=x] = \int m_P(x)\,\Pi(\mathrm dP\mid D_n,x), \notag\\
		\text{Deployment }(\mathcal T):\,
		m_{\mathcal T,n}(x;D_n) &= \mathbb E_{\mathcal T}[Y\mid D_n,X=x] = \int m_P(x)\,\mathcal T(\mathrm dP\mid D_n,x), \notag\\
		\text{Implemented }(\theta):\,
		\widehat m_{\theta,n}(x;D_n) &= \int y\,Q_{\theta,n}(\mathrm dy\mid x,D_n).\label{eq:three-conditional-targets}
	\end{align}
	In~\eqref{eq:three-conditional-targets}, $m_{\Pi,n}$ and $m_{\mathcal T,n}$ apply the same posterior averaging to $m_P(x)$ and differ only in whether Bayes' rule updates $\Pi$ or $\mathcal T$, while $\widehat m_{\theta,n}$ approximates $m_{\Pi,n}$. Under a nondegenerate $\mathcal T$, $m_{\mathcal T,n}(x;D_n)$ generally differs from $m_P(x)$ and achieves the minimum mean squared prediction error among all measurable predictors of $(D_n,x)$.
	
	\begin{example}[Gaussian linear shrinkage]\label{ex:intro-shrinkage}
		Consider $Y_i=\beta X_i+\epsilon_i$ ($i=1,\ldots,n$) and $Y=\beta X+\epsilon$. Conditional on $\beta$, let $X_1,\ldots,X_n,X$ be i.i.d.\ Rademacher, independent of $\epsilon_1,\ldots,\epsilon_n,\epsilon\stackrel{\mathrm{iid}}{\sim}N(0,1)$. Ordinary least squares (OLS) $\widehat\beta=n^{-1}\sum_{i=1}^n X_iY_i$ predicts $\widehat\beta X$ with estimation risk $1/n$. Suppose pretraining uses $\beta\sim N(0,1)$ and deployment draws $\beta\sim N(0,v^2)$ ($v>0$). The posterior means in~\eqref{eq:three-conditional-targets} are
		\[
		m_{\Pi,n}(x;D_n)=\frac{n}{n+1}\widehat\beta x,\qquad
		m_{\mathcal T,n}(x;D_n)=\frac{nv^2}{nv^2+1}\widehat\beta x.
		\]
		Under prior matching ($v^2=1$), $m_{\Pi,n}$ coincides with $m_{\mathcal T,n}$; its task-averaged estimation risk is $1/(n+1)$, and its prediction risk is $1/\{n(n+1)\}$ smaller than that of OLS. Under prior mismatch ($v^2\ne 1$), $m_{\Pi,n}$ and $m_{\mathcal T,n}$ apply different finite-sample shrinkage factors, while both converge to $\beta x$ in mean square as $n\to\infty$.
	\end{example}

	For any measurable function $h(x;D_n)$, define
	\[
		\|h\|_{L^2(\mathcal T)}^2
		=\mathbb E_{\mathcal T}\!\left[h(X;D_n)^2\right]
		=\mathbb E_{P\sim\mathcal T}\!\left[
		\mathbb E_{D_n\sim P^{\otimes n},\,X\sim P_X}\!\left\{h(X;D_n)^2\right\}
		\right],
	\]
	where $P_X$ is the covariate marginal of $P$ (with $D_n$ and $X$ independent given $P$). Write $h\in L^2(\mathcal T)$ when $\|h\|_{L^2(\mathcal T)}<\infty$. Unless otherwise stated, when a measurable predictor depends on pretraining or algorithmic randomness independent of deployment, its risk and squared $L^2(\mathcal T)$ norm also average over this randomness.

	Assuming that the law of $(D_n,X)$ under $\mathcal T$ is absolutely continuous with respect to its law under $\Pi$ and that $\widehat m_{\theta,n},m_{\Pi,n}\in L^2(\mathcal T)$, we decompose $\widehat m_{\theta,n}-m_{\mathcal T,n}$ as
	\begin{equation}\label{eq:two-term-decomposition}
		\widehat m_{\theta,n}-m_{\mathcal T,n}
		=(\widehat m_{\theta,n}-m_{\Pi,n})+(m_{\Pi,n}-m_{\mathcal T,n}),
	\end{equation}
	with implementation error and prior-mismatch error
	\[
	\varepsilon_{\mathrm{impl},n}=\|\widehat m_{\theta,n}-m_{\Pi,n}\|_{L^2(\mathcal T)},\qquad
	\varepsilon_{\mathrm{prior},n}=\|m_{\Pi,n}-m_{\mathcal T,n}\|_{L^2(\mathcal T)}.
	\]
	Under prior matching ($\Pi=\mathcal T$), or more generally whenever $m_{\Pi,n}=m_{\mathcal T,n}$ almost surely under $\mathcal T$, we have $\varepsilon_{\mathrm{prior},n}=0$. Applying the triangle inequality in $L^2(\mathcal T)$ to~\eqref{eq:two-term-decomposition} gives
	\begin{equation}\label{eq:two-term-bounds}
		(\varepsilon_{\mathrm{prior},n}-\varepsilon_{\mathrm{impl},n})_+
		\le \|\widehat m_{\theta,n}-m_{\mathcal T,n}\|_{L^2(\mathcal T)}
		\le \varepsilon_{\mathrm{impl},n}+\varepsilon_{\mathrm{prior},n}.
	\end{equation}

\section{Risk Benchmarks and Comparison Principles}\label{sec:comparative-risk}
In this section, we compare the mean squared prediction risk of $\widehat m_{\theta,n}$ with that of a competing estimator $\widehat f_n$ and an entire competing function class $\mathcal F_n$ at sample size $n$ under $\mathcal T$. We first decompose a competitor's excess risk into function-class approximation error and estimation error, and then combine this decomposition with~\eqref{eq:two-term-bounds} to obtain risk-comparison criteria under prior matching and prior mismatch.

\subsection[Competitor Excess Risk and Function-Class Approximation]{Competitor Excess Risk and Function-Class Approximation}\label{sec:consistency-risk-comparison}
Given the context sample $D_n$, a competing method constructs an estimator $\widehat f_n(x;D_n)$, possibly using data-dependent tuning and algorithmic randomization independent of deployment. For any predictor $h\in L^2(\mathcal T)$ (such as $\widehat f_n$ or $\widehat m_{\theta,n}$), define its mean squared prediction risk and excess risk relative to $m_{\mathcal T,n}$ under $\mathcal T$ by
\[
R_{\mathcal T}(h)=\mathbb E\!\left[\bigl\{Y-h(X;D_n)\bigr\}^2\right],\qquad
\mathcal E_{\mathcal T,n}(h)=\|h-m_{\mathcal T,n}\|_{L^2(\mathcal T)}^2.
\]

Beyond a single estimator $\widehat f_n$, we also consider uniform comparisons over a nonempty deterministic function class $\mathcal F_n$ whose capacity may depend on $n$. Define the \emph{approximation error} of $\mathcal F_n$ to $m_{\mathcal T,n}$ by
\[
C_n(\mathcal F_n)=\mathbb E_{\mathcal T}\!\left[\inf_{f\in\mathcal F_n}\int\bigl\{f(x)-m_{\mathcal T,n}(x;D_n)\bigr\}^2\,\nu_{D_n}(\mathrm dx)\right],
\]
where $\nu_{D_n}$ is the conditional distribution of $X$ given $D_n$ under $\mathcal T$. Here the conditional infimum (assumed measurable) is taken inside the expectation so that partitions, weights, or tuning parameters within $\mathcal F_n$ may adapt arbitrarily to $D_n$. The following assumption specifies the competing estimators associated with $\mathcal F_n$.

\begin{assumption}[Function-class competitor]\label{ass:competitor-class}
Given a nonempty deterministic function class $\mathcal F_n$, the estimator $\widehat f_n(\cdot;D_n)$ belongs to $\mathcal F_n$ almost surely and is selected before observing the query point $X$.
\end{assumption}

Under Assumption~\ref{ass:competitor-class}, we decompose $\mathcal E_{\mathcal T,n}(\widehat f_n)$ as
\begin{equation}\label{eq:competitor-excess-decomposition}
	\mathcal E_{\mathcal T,n}(\widehat f_n)=C_n(\mathcal F_n)+\left\{\mathcal E_{\mathcal T,n}(\widehat f_n)-C_n(\mathcal F_n)\right\},
\end{equation}
where $\mathcal E_{\mathcal T,n}(\widehat f_n)-C_n(\mathcal F_n)\ge 0$ is the \emph{estimation error}. If $m_{\mathcal T,n}(\cdot;D_n)\in\mathcal F_n$ almost surely (as for linear predictors in Example~\ref{ex:intro-shrinkage}), then $C_n(\mathcal F_n)=0$: no predictor outperforms all of $\mathcal F_n$ uniformly, and comparisons with $\widehat f_n$ depend solely on its estimation error. By contrast, when $C_n(\mathcal F_n)>0$, every $\widehat f_n$ satisfying Assumption~\ref{ass:competitor-class} has excess risk at least $C_n(\mathcal F_n)$, allowing a predictor with smaller excess risk to outperform all of $\mathcal F_n$ uniformly; the following assumption formalizes this condition.

\begin{assumption}[Function-class approximation lower bound]\label{ass:class-gap}
The conditional infimum defining $C_n(\mathcal F_n)$ is measurable, and its expectation satisfies $C_n(\mathcal F_n)\ge G_n$ for some $G_n>0$.
\end{assumption}

\subsection[Comparative Risk Bounds and Comparison Criteria]{Comparative Risk Bounds and Comparison Criteria}
We now combine the TFM error bounds~\eqref{eq:two-term-bounds} with the competitor decomposition of Section~\ref{sec:consistency-risk-comparison}. Lemma~\ref{lem:risk-comparison} expresses any prediction-risk difference as a difference of excess risks around $m_{\mathcal T,n}$ and bounds it in terms of $\varepsilon_{\mathrm{impl},n}$ and $\varepsilon_{\mathrm{prior},n}$.

\begin{lemma}[Risk identities and comparison bounds]\label{lem:risk-comparison}
Suppose $\widehat m_{\theta,n},m_{\Pi,n}\in L^2(\mathcal T)$, and let $\widehat f_n\in L^2(\mathcal T)$ be any competing estimator as in Section~\ref{sec:consistency-risk-comparison}.
\begin{enumerate}[label=(\roman*),leftmargin=*]
\item The posterior mean $m_{\mathcal T,n}$ minimizes $R_{\mathcal T}$ over $L^2(\mathcal T)$ with Bayes risk $R_{\mathcal T}(m_{\mathcal T,n})$, and
\[
R_{\mathcal T}(\widehat f_n)=R_{\mathcal T}(m_{\mathcal T,n})+\mathcal E_{\mathcal T,n}(\widehat f_n),\qquad
R_{\mathcal T}(\widehat f_n)-R_{\mathcal T}(\widehat m_{\theta,n})
=\mathcal E_{\mathcal T,n}(\widehat f_n)-\mathcal E_{\mathcal T,n}(\widehat m_{\theta,n}).
\]

\item The risk difference satisfies
\begin{equation}\label{eq:class-risk-margin}
	R_{\mathcal T}(\widehat f_n)-R_{\mathcal T}(\widehat m_{\theta,n})
	\ge\mathcal E_{\mathcal T,n}(\widehat f_n)-(\varepsilon_{\mathrm{impl},n}+\varepsilon_{\mathrm{prior},n})^2
	\ge G_n-(\varepsilon_{\mathrm{impl},n}+\varepsilon_{\mathrm{prior},n})^2,
\end{equation}
where, under Assumption~\ref{ass:class-gap}, the second inequality holds uniformly over all $\widehat f_n$ satisfying Assumption~\ref{ass:competitor-class} (hereafter, uniformly over $\mathcal F_n$). Moreover,
\begin{equation}\label{eq:erm-task-margin}
	R_{\mathcal T}(\widehat m_{\theta,n})-R_{\mathcal T}(\widehat f_n)
	\ge(\varepsilon_{\mathrm{prior},n}-\varepsilon_{\mathrm{impl},n})_+^2-\mathcal E_{\mathcal T,n}(\widehat f_n).
\end{equation}
Under prior matching ($\varepsilon_{\mathrm{prior},n}=0$),
\begin{equation}\label{eq:matched-implemented-risk}
	R_{\mathcal T}(\widehat f_n)-R_{\mathcal T}(\widehat m_{\theta,n})
	=\mathcal E_{\mathcal T,n}(\widehat f_n)-\varepsilon_{\mathrm{impl},n}^2.
\end{equation}
\end{enumerate}
\end{lemma}

\paragraph{Comparisons with an estimator or a function class.}
Combining~\eqref{eq:competitor-excess-decomposition} with~\eqref{eq:class-risk-margin} gives the sufficient conditions in Table~\ref{tab:two-by-two} for $\widehat m_{\theta,n}$ to achieve smaller risk relative to a specific estimator $\widehat f_n$ or uniformly over $\mathcal F_n$, according to whether $C_n(\mathcal F_n)=0$ or $C_n(\mathcal F_n)\ge G_n>0$.

\begin{table}[t]
\centering\small
\caption{Sufficient conditions for $\widehat m_{\theta,n}$ to achieve smaller prediction risk.}\label{tab:two-by-two}
\begin{tabular*}{\textwidth}{@{\extracolsep{\fill}}lll@{}}
\toprule
Approximation error & Uniformly over $\mathcal F_n$ & Specific estimator $\widehat f_n\in\mathcal F_n$ \\
\midrule
$C_n(\mathcal F_n)=0$
& No positive uniform risk reduction
& $(\varepsilon_{\mathrm{impl},n}+\varepsilon_{\mathrm{prior},n})^2<\mathcal E_{\mathcal T,n}(\widehat f_n)$ \\
&
& (estimation error only) \\[4pt]
$C_n(\mathcal F_n)\ge G_n>0$
& $(\varepsilon_{\mathrm{impl},n}+\varepsilon_{\mathrm{prior},n})^2<G_n$
& $(\varepsilon_{\mathrm{impl},n}+\varepsilon_{\mathrm{prior},n})^2<\mathcal E_{\mathcal T,n}(\widehat f_n)$ \\
& (approximation error)
& (approximation $+$ estimation error) \\
\bottomrule
\end{tabular*}
\end{table}

\paragraph{Comparison regimes under prior mismatch and matching.}
Under prior mismatch ($\varepsilon_{\mathrm{prior},n}>0$), \eqref{eq:erm-task-margin} and~\eqref{eq:class-risk-margin} imply $R_{\mathcal T}(\widehat f_n)<R_{\mathcal T}(\widehat m_{\theta,n})$ for $\mathcal E_{\mathcal T,n}(\widehat f_n)<(\varepsilon_{\mathrm{prior},n}-\varepsilon_{\mathrm{impl},n})_+^2$ and $R_{\mathcal T}(\widehat m_{\theta,n})<R_{\mathcal T}(\widehat f_n)$ for $\mathcal E_{\mathcal T,n}(\widehat f_n)>(\varepsilon_{\mathrm{impl},n}+\varepsilon_{\mathrm{prior},n})^2$. Between these two thresholds, these bounds alone do not establish a strict risk ordering. Under prior matching ($\varepsilon_{\mathrm{prior},n}=0$), \eqref{eq:matched-implemented-risk} gives $R_{\mathcal T}(\widehat f_n)<R_{\mathcal T}(\widehat m_{\theta,n})$ if and only if $\mathcal E_{\mathcal T,n}(\widehat f_n)<\varepsilon_{\mathrm{impl},n}^2$.

\section[Gaussian Linear Regression: Explicit Risk Comparisons]{Gaussian Linear Regression: Explicit Risk Comparisons}\label{sec:gaussian-linear}
We first instantiate the framework of Section~\ref{sec:comparative-risk} in Gaussian linear regression. Section~\ref{sec:linear-model-prediction} specifies the model and posterior benchmark, Section~\ref{sec:linear-exact-comparisons} compares $\widehat m_{\theta,n}$ under prior matching against linear estimators (OLS and ridge regression) and piecewise-constant predictors, and Section~\ref{sec:linear-convergence-mismatch} analyzes prior mismatch.

\subsection[Model and Posterior Benchmark]{Model and Posterior Benchmark}\label{sec:linear-model-prediction}

For $d,n\ge1$ and $\sigma^2>0$, let $X_1,\ldots,X_n,X\stackrel{\mathrm{iid}}{\sim}P_X$ on $\mathbb R^d$ with $\mathbf C_X=\mathbb E[XX^\top]$ finite and nonzero, and set $\mathbf X=(X_1,\ldots,X_n)^\top\in\mathbb R^{n\times d}$. Conditional on $\beta\in\mathbb R^d$, the context responses $\mathbf Y=(Y_1,\ldots,Y_n)^\top$ and query response $Y$ are given by
\begin{align*}
	\mathbf Y&=\mathbf X\beta+\boldsymbol\epsilon, &\qquad \boldsymbol\epsilon&=(\epsilon_1,\ldots,\epsilon_n)^\top\sim N_n(0,\sigma^2I_n),\\
	Y&=X^\top\beta+\epsilon, &\qquad \epsilon&\sim N(0,\sigma^2),
\end{align*}
where $(\mathbf X,X)$, $\boldsymbol\epsilon$, and $\epsilon$ are mutually independent, and $D_n=(\mathbf X,\mathbf Y)$. Drawing $\beta\sim N_d(0,\Sigma_{\mathcal T})$ ($\Sigma_{\mathcal T}\succ0$) independently of $(\mathbf X,X,\boldsymbol\epsilon,\epsilon)$ defines the deployment task distribution $\mathcal T$.

Under $\mathcal T$, $\beta\mid D_n\sim N_d(\widehat\beta_B,\mathbf V_{\beta,n})$ with
\begin{equation}\label{eq:linear-posterior}
\mathbf V_{\beta,n}=(\Sigma_{\mathcal T}^{-1}+\sigma^{-2}\mathbf X^\top\mathbf X)^{-1}, \qquad
\widehat\beta_B=\mathbf V_{\beta,n}\sigma^{-2}\mathbf X^\top\mathbf Y,
\end{equation}
and the deployment posterior mean is $m_{\mathcal T,n}(x;D_n)=x^\top\widehat\beta_B$. Since $\mathbb E_{\mathcal T}[\{X^\top(\beta-\widehat\beta_B)\}^2]=\mathbb E_{\mathbf X}[\operatorname{tr}(\mathbf C_X\mathbf V_{\beta,n})]$, evaluating $R_{\mathcal T}(m_{\mathcal T,n})$ and applying Lemma~\ref{lem:risk-comparison}(i) to any $h\in L^2(\mathcal T)$ give
\begin{equation}\label{eq:linear-main-risk-benchmark}
  R_{\mathcal T}(m_{\mathcal T,n})=\sigma^2+\mathbb E_{\mathbf X}\!\left[\operatorname{tr}(\mathbf C_X\mathbf V_{\beta,n})\right],\qquad
  R_{\mathcal T}(h)=R_{\mathcal T}(m_{\mathcal T,n})+\mathcal E_{\mathcal T,n}(h).
\end{equation}

\subsection[Prior Matching: Linear Estimators and Tree Ensembles]{Prior Matching: Linear Estimators and Tree Ensembles}\label{sec:linear-exact-comparisons}
Throughout this subsection, assume prior matching ($\Pi=\mathcal T$), so that $m_{\Pi,n}=m_{\mathcal T,n}$ and $\varepsilon_{\mathrm{prior},n}=0$. We compare $\widehat m_{\theta,n}$ with linear estimators and piecewise-constant predictors, and then characterize its squared implementation error $\varepsilon_{\mathrm{impl},n}^2$.

\paragraph{Linear class ($C_n(\mathcal F_{\mathrm{lin}})=0$).}
Consider the linear class $\mathcal F_{\mathrm{lin}}=\{x\mapsto x^\top b:b\in\mathbb R^d\}$. Since $m_{\mathcal T,n}(\cdot;D_n)\in\mathcal F_{\mathrm{lin}}$, no predictor achieves uniformly smaller risk over this class, and comparisons with specific linear estimators depend on their finite-sample estimation errors. We consider OLS and ridge regression.

\begin{proposition}[Exact risk comparison with OLS]\label{prop:linear-risk}
Under the Gaussian linear model of Section~\ref{sec:linear-model-prediction}, if $\mathbf X^\top\mathbf X$ is almost surely invertible with $\mathbb E_{\mathbf X}[\operatorname{tr}\{\mathbf C_X(\mathbf X^\top\mathbf X)^{-1}\}]<\infty$, the OLS estimator $\widehat f_{\mathrm{OLS},n}(x;D_n)=x^\top(\mathbf X^\top\mathbf X)^{-1}\mathbf X^\top\mathbf Y$ satisfies
\begin{align*}
  R_{\mathcal T}(\widehat f_{\mathrm{OLS},n})&=\sigma^2+\sigma^2\mathbb E_{\mathbf X}\!\left[\operatorname{tr}\!\left\{\mathbf C_X(\mathbf X^\top\mathbf X)^{-1}\right\}\right],\\
  \mathcal E_{\mathcal T,n}(\widehat f_{\mathrm{OLS},n})&=\mathbb E_{\mathbf X}\!\left(\operatorname{tr}\!\left[\mathbf C_X\bigl\{\sigma^2(\mathbf X^\top\mathbf X)^{-1}-\mathbf V_{\beta,n}\bigr\}\right]\right)>0.
\end{align*}
Consequently, for any $\widehat m_{\theta,n}\in L^2(\mathcal T)$,
\begin{equation}\label{eq:linear-implemented-gap}
R_{\mathcal T}(\widehat f_{\mathrm{OLS},n})-R_{\mathcal T}(\widehat m_{\theta,n})=\mathcal E_{\mathcal T,n}(\widehat f_{\mathrm{OLS},n})-\varepsilon_{\mathrm{impl},n}^2.
\end{equation}
\end{proposition}

To make the dependence on $(n,d,\sigma^2,\tau^2)$ explicit, consider the isotropic Gaussian setting $\Sigma_{\mathcal T}=\tau^2I_d$ ($\tau>0$) and $X_i\stackrel{\mathrm{iid}}{\sim}N_d(0,I_d)$ with $n>d+1$. Applying Jensen's inequality to the eigenvalues of $\mathbf X^\top\mathbf X$ gives $\mathcal E_{\mathcal T,n}(\widehat f_{\mathrm{OLS},n})\ge d\sigma^4/\{n(n\tau^2+\sigma^2)\}$, and~\eqref{eq:linear-implemented-gap} then yields
\begin{equation}\label{eq:linear-orthogonal-ols}
	R_{\mathcal T}(\widehat f_{\mathrm{OLS},n})-R_{\mathcal T}(\widehat m_{\theta,n})
	\ge\frac{d\sigma^4}{n(n\tau^2+\sigma^2)}-\varepsilon_{\mathrm{impl},n}^2.
\end{equation}
Thus any $\widehat m_{\theta,n}$ with $\varepsilon_{\mathrm{impl},n}^2<d\sigma^4/\{n(n\tau^2+\sigma^2)\}$ achieves smaller risk than OLS. As $n\to\infty$ with $(d,\tau^2,\sigma^2)$ fixed, $\mathcal E_{\mathcal T,n}(\widehat f_{\mathrm{OLS},n})\asymp n^{-2}$, so OLS achieves smaller risk if $n^2\varepsilon_{\mathrm{impl},n}^2\to\infty$.

\Needspace{4\baselineskip}
\begin{remark}[Ridge regression and unknown penalty]\label{rem:linear-ridge}
In the isotropic Gaussian setting above, the ridge estimator $\widehat f_{\lambda,n}(x;D_n)=x^\top(\mathbf X^\top\mathbf X+\lambda I_d)^{-1}\mathbf X^\top\mathbf Y$ ($\lambda\ge0$) coincides with $m_{\mathcal T,n}$ in~\eqref{eq:linear-posterior} at the oracle penalty $\lambda^\star=\sigma^2/\tau^2$, whereas any fixed $\lambda\ne\lambda^\star$ incurs
\[
\mathcal E_{\mathcal T,n}(\widehat f_{\lambda,n})
=(\tau^2\lambda-\sigma^2)^2\,\mathbb E_{\mathbf X}\!\left(\operatorname{tr}\!\left[\mathbf X^\top\mathbf X(\mathbf X^\top\mathbf X+\lambda I_d)^{-2}(\tau^2\mathbf X^\top\mathbf X+\sigma^2I_d)^{-1}\right]\right)>0,
\]
which, like OLS ($\lambda=0$), is of order $n^{-2}$ as $n\to\infty$ for fixed $(d,\tau^2,\sigma^2)$. Since $\lambda^\star$ is generally unknown, tuning $\lambda$ on $D_n$ instead (for example, by cross-validation) can add small-$n$ variability, whereas pretraining under $\Pi=\mathcal T$ targets $m_{\Pi,n}=\widehat f_{\lambda^\star,n}$ directly.
\end{remark}

\paragraph{Piecewise-constant class ($C_n(\mathcal F_{\mathrm{tree},n})>0$).}
Consider next, for a deterministic integer $J_n\ge1$, the piecewise-constant class on $[0,1]^d$,
\begin{equation}\label{eq:rect-piecewise-class}
\mathcal F_{\mathrm{tree},n}=\left\{f\in L^2([0,1]^d):f(x)=c_j\text{ on }\prod_{k=1}^d(t_{k,j_k-1},t_{k,j_k})\text{ for all }j\in\{1,\ldots,J_n\}^d\right\},
\end{equation}
over $c_j\in\mathbb R$ and $0=t_{k,0}\le\cdots\le t_{k,J_n}=1$ ($k=1,\ldots,d$).

\begin{proposition}[Exact approximation error of $\mathcal F_{\mathrm{tree},n}$]\label{prop:linear-tree-gap}
	For $P_X=\mathrm{Unif}([0,1]^d)$,
\begin{equation}\label{eq:linear-tree-gap}
	C_n(\mathcal F_{\mathrm{tree},n})
	=\mathbb E_{\mathcal T}\!\left[\inf_{f\in\mathcal F_{\mathrm{tree},n}}\|f-m_{\mathcal T,n}\|_{L^2([0,1]^d)}^2\right]
	=\frac{\operatorname{tr}\bigl(\Sigma_{\mathcal T}-\mathbb E_{\mathbf X}[\mathbf V_{\beta,n}]\bigr)}{12J_n^2}>0.
\end{equation}
	Hence, for any $\widehat m_{\theta,n}\in L^2(\mathcal T)$ and $\widehat f_n\in L^2(\mathcal T)$ satisfying Assumption~\ref{ass:competitor-class} for $\mathcal F_{\mathrm{tree},n}$,
	\[
	R_{\mathcal T}(\widehat f_n)-R_{\mathcal T}(\widehat m_{\theta,n})
	\ge C_n(\mathcal F_{\mathrm{tree},n})-\varepsilon_{\mathrm{impl},n}^2.
	\]
\end{proposition}

Approximating $x^\top\widehat\beta_B$ in $\mathcal F_{\mathrm{tree},n}$ incurs positive error whenever $\widehat\beta_B\ne0$, and evaluating $x^\top\widehat\beta_B$ at the cell midpoints of a regular $J_n^d$ grid attains~\eqref{eq:linear-tree-gap}. Since $\mathbb E_{\mathbf X}[\operatorname{tr}(\mathbf V_{\beta,n})]$ decreases strictly with $n$, $C_n(\mathcal F_{\mathrm{tree},n})$ increases strictly with $n$ for fixed $J_n$ and decays at rate $J_n^{-2}$ as $J_n\to\infty$. Moreover, for deterministic integers $T_n,M_{1,n},\ldots,M_{T_n,n}\ge1$, an additive ensemble of at most $T_n$ axis-aligned constant-leaf trees with at most $M_{t,n}$ leaves in tree $t$ (covering random forests and boosted trees) uses at most $\sum_{t=1}^{T_n}(M_{t,n}-1)$ thresholds per coordinate and hence belongs to $\mathcal F_{\mathrm{tree},n}$ with $J_n=1+\sum_{t=1}^{T_n}(M_{t,n}-1)$.

\paragraph{Implementation error in linear in-context learning.} Under $\Sigma_{\mathcal T}=\tau^2I_d$ and $P_X=N_d(0,I_d)$, we examine how $\varepsilon_{\mathrm{impl},n}^2$ depends on model architecture and $N_{\mathrm{ep}}$ for matched pretraining context sizes $n_e\equiv n$. Since TFMs typically use transformers, we consider two attention-based models: single-layer linear self-attention $\widehat m_{\theta,n}(x;D_n)=n^{-1}\sum_{i=1}^n(x^\top\theta X_i)Y_i$ ($\theta\in\mathbb R^{d\times d}$) \citep{Wu2024PretrainingTasks} and multi-layer transformers with residual self-attention and feed-forward layers \citep{Bai2023Statisticians}.
\begin{enumerate}[label=(\roman*),leftmargin=*,listparindent=\parindent,parsep=2pt]
\item \emph{Single-layer linear self-attention.}
Comparing $\widehat m_{\theta,n}$ with $m_{\mathcal T,n}$ in~\eqref{eq:linear-posterior} gives
\begin{align*}
  \widehat m_{\theta,n}(x;D_n) &= x^\top\theta\bigl(n^{-1}\mathbf X^\top\mathbf Y\bigr),\\
  m_{\mathcal T,n}(x;D_n) &= x^\top\!\left(n^{-1}\mathbf X^\top\mathbf X+\frac{\sigma^2}{n\tau^2}I_d\right)^{\!-1}\!\bigl(n^{-1}\mathbf X^\top\mathbf Y\bigr).
\end{align*}
In particular, $\|\widehat m_{\theta,n}-m_{\mathcal T,n}\|_{L^2(\mathcal T)}>0$ for every fixed $\theta\in\mathbb R^{d\times d}$. By \citet[Theorem~3.1]{Wu2024PretrainingTasks}, the population-optimal weight at context size $n$ is $\theta_n^\star=[n\tau^2/\{(n+d+1)\tau^2+\sigma^2\}]I_d$. For any pretrained predictor $\widehat m_{\widehat\theta,n}$ with $\mathbb E\|\widehat\theta\|_F^2<\infty$, orthogonal projection gives
\begin{equation}\label{eq:single-layer-decomp}
	\varepsilon_{\mathrm{impl},n}^2
	=\bigl\|\widehat m_{\theta_n^\star,n}-m_{\mathcal T,n}\bigr\|_{L^2(\mathcal T)}^2
	+\frac{(n+d+1)\tau^2+\sigma^2}{n}\,\mathbb E\bigl\|\widehat\theta-\theta_n^\star\bigr\|_F^2.
\end{equation}
Here the first term is the approximation error and the second is the pretraining estimation error. Starting from zero, apply the update of \citet[Eq.~(6)]{Wu2024PretrainingTasks} over $N_{\mathrm{ep}}\ge2$ episodes in $J=\lceil\log_2 N_{\mathrm{ep}}\rceil$ stages of $\lfloor N_{\mathrm{ep}}/J\rfloor$ episodes each, adding any remainder to the last stage. With a sufficiently small fixed initial step size halved at each stage transition, the second term is $O(N_{\mathrm{ep}}^{-1}\log N_{\mathrm{ep}})$ for fixed $(n,d,\tau^2,\sigma^2)$. Let $n_\star=(d+1+\sigma^2/\tau^2)^2/(d+1)$. For fixed $n$ with $d+1<n<n_\star$, $\widehat m_{\widehat\theta,n}$ achieves smaller risk than OLS for sufficiently large $N_{\mathrm{ep}}$. For $n>n_\star$, however, OLS achieves smaller risk than $\widehat m_{\theta_n^\star,n}$, and hence than $\widehat m_{\widehat\theta,n}$ for any $N_{\mathrm{ep}}$. As $n\to\infty$ with $(d,\tau^2,\sigma^2)$ fixed, the approximation error equals $d(d+1)\tau^2/n+O(n^{-2})$, whereas $\mathcal E_{\mathcal T,n}(\widehat f_{\mathrm{OLS},n})\asymp n^{-2}$.
\item \emph{Multi-layer transformers.}
Under the prior scaling $\tau^2=1/d$ (so $\mathbb E[\|\beta\|_2^2]=1$) and fixed $\sigma^2>0$, for any $\varepsilon\in(0,1)$ and $n\ge\max\{d/10,\,C\log(2/\varepsilon)\}$ with $C>0$ depending on $\sigma^2$, \citet[Corollary~6]{Bai2023Statisticians} construct a transformer of depth $L=O(\log(2/\varepsilon))$ with parameters $\theta^\star$ whose clipped output $\widehat m_{\theta^\star,n}$ satisfies
\[
\bigl\|\widehat m_{\theta^\star,n}-m_{\mathcal T,n}\bigr\|_{L^2(\mathcal T)}^2\le\varepsilon.
\]
For a norm-bounded, clipped $L$-layer transformer class as in \citet[Appendix~K.1]{Bai2023Statisticians}, a measurable minimizer $\widehat\theta$ of the empirical squared loss on $N_{\mathrm{ep}}$ episodes has excess risk $\widetilde O(N_{\mathrm{ep}}^{-1/2})$ relative to the best predictor in the class as $N_{\mathrm{ep}}\to\infty$. When the norm and clipping bounds are chosen to include $\widehat m_{\theta^\star,n}$,~\eqref{eq:linear-main-risk-benchmark} yields $\varepsilon_{\mathrm{impl},n}^2\le\varepsilon+\widetilde O(N_{\mathrm{ep}}^{-1/2})$. By~\eqref{eq:linear-implemented-gap}, achieving smaller risk than OLS requires $\varepsilon_{\mathrm{impl},n}^2<\mathcal E_{\mathcal T,n}(\widehat f_{\mathrm{OLS},n})$. For fixed $(d,\sigma^2)$ and sufficiently large $n$, since $\mathcal E_{\mathcal T,n}(\widehat f_{\mathrm{OLS},n})\asymp n^{-2}$, this condition holds with $\varepsilon=\tfrac{1}{2}\mathcal E_{\mathcal T,n}(\widehat f_{\mathrm{OLS},n})$ and depth $L=O(\log n)$ once $N_{\mathrm{ep}}$ is sufficiently large.
\end{enumerate}

\subsection[Prior Mismatch: Mean, Covariance, and Rank Deficiency]{Prior Mismatch: Mean, Covariance, and Rank Deficiency}\label{sec:linear-convergence-mismatch}
When $\Pi\ne\mathcal T$, $\varepsilon_{\mathrm{prior},n}$ enters the risk comparisons with $\mathcal F_{\mathrm{tree},n}$ and OLS through~\eqref{eq:class-risk-margin}--\eqref{eq:erm-task-margin}. To see how $\varepsilon_{\mathrm{prior},n}^2$ varies with $n$, consider the Gaussian linear model of Section~\ref{sec:linear-model-prediction} with $\mathbf C_X\succ0$, where pretraining draws $\beta\sim N_d(\mu_\Pi,\Sigma_\Pi)$ with $\mu_\Pi\in\mathbb R^d$ and $\Sigma_\Pi\succeq0$. For $\Sigma_\Pi\succ0$, comparing $m_{\Pi,n}$ with $m_{\mathcal T,n}$ in~\eqref{eq:linear-posterior} gives
\begin{align*}
  m_{\Pi,n}(x;D_n) &= x^\top\bigl(\Sigma_\Pi^{-1}+\sigma^{-2}\mathbf X^\top\mathbf X\bigr)^{-1}\sigma^{-2}\mathbf X^\top\mathbf Y
  + x^\top\bigl(\Sigma_\Pi^{-1}+\sigma^{-2}\mathbf X^\top\mathbf X\bigr)^{-1}\Sigma_\Pi^{-1}\mu_\Pi,\\
  m_{\mathcal T,n}(x;D_n) &= x^\top\bigl(\Sigma_{\mathcal T}^{-1}+\sigma^{-2}\mathbf X^\top\mathbf X\bigr)^{-1}\sigma^{-2}\mathbf X^\top\mathbf Y.
\end{align*}
We consider two cases:
\begin{enumerate}[label=(\roman*),leftmargin=*,listparindent=\parindent,parsep=2pt,beginpenalty=10000]
\item \emph{Full-rank prior covariance ($\Sigma_\Pi\succ0$).} For any $\Pi\ne\mathcal T$ with $\Sigma_\Pi\succ0$, $\varepsilon_{\mathrm{prior},n}^2>0$ and $\varepsilon_{\mathrm{prior},n}^2\to0$ as $n\to\infty$ with $(d,P_X,\Sigma_{\mathcal T},\sigma^2,\mu_\Pi,\Sigma_\Pi)$ fixed. We consider two special cases:
\begin{enumerate}[label=(\alph*),leftmargin=*,parsep=1pt]
\item \emph{Prior-mean mismatch ($\mu_\Pi\ne0$, $\Sigma_\Pi=\Sigma_{\mathcal T}$).} Here the squared prior-mismatch error is $\varepsilon_{\mathrm{prior},n}^2=\mu_\Pi^\top\Sigma_{\mathcal T}^{-1}\mathbb E_{\mathbf X}(\mathbf V_{\beta,n}\mathbf C_X\mathbf V_{\beta,n})\Sigma_{\mathcal T}^{-1}\mu_\Pi>0$. Under $P_X=N_d(0,I_d)$ with fixed $d$, $\varepsilon_{\mathrm{prior},n}^2$ is of order $n^{-2}$ as $n\to\infty$, matching the order of $\mathcal E_{\mathcal T,n}(\widehat f_{\mathrm{OLS},n})$ in Section~\ref{sec:linear-exact-comparisons}. In particular, for $\Sigma_{\mathcal T}=\tau^2I_d$ with $\tau>0$, \[ \frac{\mathcal E_{\mathcal T,n}(m_{\Pi,n})}{\mathcal E_{\mathcal T,n}(\widehat f_{\mathrm{OLS},n})} \longrightarrow \frac{\|\mu_\Pi\|_2^2}{d\tau^2}. \]
\item \emph{Covariance mismatch ($\mu_\Pi=0$, $\Sigma_\Pi\ne\Sigma_{\mathcal T}$).} Under the same Gaussian design, $\varepsilon_{\mathrm{prior},n}^2\asymp n^{-2}$, and for $\Sigma_{\mathcal T}=\tau^2I_d$ and $\Sigma_\Pi=\tau_\Pi^2I_d$ with $\tau,\tau_\Pi>0$, \[ \frac{\mathcal E_{\mathcal T,n}(m_{\Pi,n})}{\mathcal E_{\mathcal T,n}(\widehat f_{\mathrm{OLS},n})} \longrightarrow \left(1-\frac{\tau^2}{\tau_\Pi^2}\right)^2. \]
\end{enumerate}
If $\varepsilon_{\mathrm{impl},n}=o(n^{-1})$, both limits hold with $\widehat m_{\theta,n}$ in place of $m_{\Pi,n}$. Thus, for sufficiently large $n$, $\widehat m_{\theta,n}$ achieves smaller risk than OLS when $\|\mu_\Pi\|_2^2<d\tau^2$ in~(a) or $\tau_\Pi^2/\tau^2>1/2$ in~(b), whereas OLS achieves smaller risk when $\|\mu_\Pi\|_2^2>d\tau^2$ or $\tau_\Pi^2/\tau^2<1/2$.
\item \emph{Rank-deficient prior covariance ($\operatorname{rank}(\Sigma_\Pi)<d$).} Here $\Pi$ assigns zero prior variance along the null space of $\Sigma_\Pi$, so $D_n$ cannot update the corresponding components of $\beta$ for any $n$; unlike in~(i), $\inf_{n\ge1}\varepsilon_{\mathrm{prior},n}^2>0$. Under $P_X=N_d(0,I_d)$ with fixed $d$, $\mathcal E_{\mathcal T,n}(\widehat f_{\mathrm{OLS},n})\asymp n^{-2}$. Hence, if $\varepsilon_{\mathrm{impl},n}=o(1)$, then $(\varepsilon_{\mathrm{prior},n}-\varepsilon_{\mathrm{impl},n})_+^2>\mathcal E_{\mathcal T,n}(\widehat f_{\mathrm{OLS},n})$ for all sufficiently large $n$, and OLS achieves smaller risk than $\widehat m_{\theta,n}$ by~\eqref{eq:erm-task-margin}.
\end{enumerate}

\section{Comparative Risk in Nonparametric Regression}\label{sec:constructive-risk}
We next instantiate the framework of Section~\ref{sec:comparative-risk} in nonparametric regression, studying Gaussian process (GP) regression in Section~\ref{sec:bayesian-gp} and smooth regression over H\"older classes in Section~\ref{sec:smooth-regression}.

\subsection[Gaussian Process Regression]{Gaussian Process Regression}\label{sec:bayesian-gp}
Fix $d\ge1$, $n\ge1$, and $\sigma^2>0$, let $X_1,\ldots,X_n,X\stackrel{\mathrm{iid}}{\sim}P_X$ on $[0,1]^d$, and write $\mathbf X=(X_1,\ldots,X_n)^\top$, $\mathbf Y=(Y_1,\ldots,Y_n)^\top$, and $D_n=(\mathbf X,\mathbf Y)$. Consider the GP regression model \citep{Rasmussen2006GPML}
\[
  f\sim\mathrm{GP}(0,k),\qquad
  Y_i=f(X_i)+\epsilon_i\quad(i=1,\ldots,n),\qquad
  Y=f(X)+\epsilon,
\]
where $\mathrm{GP}(0,k)$ denotes a centered Gaussian process on $[0,1]^d$ independent of $(\mathbf X,X)$ with covariance $\operatorname{Cov}(f(x),f(x'))=k(x,x')$, and $\epsilon_1,\ldots,\epsilon_n,\epsilon\stackrel{\mathrm{iid}}{\sim}N(0,\sigma^2)$ are independent of $(f,\mathbf X,X)$. We take $k$ to be the isotropic squared-exponential kernel $k(x,x')=\tau^2\exp\{-\|x-x'\|_2^2/(2\ell^2)\}$ with $\tau,\ell>0$. Each realization $f$ defines a regression task, and $f\sim\mathrm{GP}(0,k)$ induces the deployment task distribution $\mathcal T$.

Conditional on $\mathbf X$, let $\mathbf K_n=(k(X_i,X_j))_{i,j=1}^n$ and $k_n(x)=(k(X_1,x),\ldots,k(X_n,x))^\top$. Under $\mathcal T$, Gaussian conditioning gives $f(x)\mid D_n\sim N(m_{\mathcal T,n}(x;D_n),\,v_n(x))$ and $Y\mid(D_n,\mbox{$X=x$})\sim N(m_{\mathcal T,n}(x;D_n),\,v_n(x)+\sigma^2)$, with
\begin{align}
  m_{\mathcal T,n}(x;D_n)
  &=k_n(x)^\top(\mathbf K_n+\sigma^2 I_n)^{-1}\mathbf Y,\notag\\
  v_n(x)
  &=k(x,x)-k_n(x)^\top(\mathbf K_n+\sigma^2 I_n)^{-1}k_n(x).\label{eq:gp-ideal-predictive}
\end{align}

Section~\ref{sec:gp-tree-gap} compares $\widehat m_{\theta,n}$ under prior matching with kernel ridge regression and piecewise-constant predictors, and bounds $\varepsilon_{\mathrm{impl},n}^2$; Section~\ref{sec:erm-gp-example} analyzes prior mismatch.

\subsubsection[Prior Matching: Kernel Ridge Regression and Tree Ensembles]{Prior Matching: Kernel Ridge Regression and Tree Ensembles}\label{sec:gp-tree-gap}
Throughout Section~\ref{sec:gp-tree-gap}, assume prior matching ($\Pi=\mathcal T$).

\paragraph{RKHS class ($C_n(\mathcal H_k)=0$).}
Let $\mathcal H_k$ denote the reproducing kernel Hilbert space (RKHS) of $k$. By~\eqref{eq:gp-ideal-predictive}, $m_{\mathcal T,n}(\cdot;D_n)$ is a linear combination of $k(X_1,\cdot),\ldots,k(X_n,\cdot)$ and thus belongs to $\mathcal H_k$ for every $D_n$, so $C_n(\mathcal H_k)=0$ and no predictor achieves uniformly smaller risk over $\mathcal H_k$. Comparisons within $\mathcal H_k$ therefore focus on specific estimators through their estimation error. Consider kernel ridge regression (KRR) with penalty parameter $\lambda>0$,
\begin{equation}\label{eq:krr-estimator}
	\widehat f_{\mathrm{KRR},\lambda,n}(\cdot;D_n)
	=\arg\min_{g\in\mathcal H_k}
	\left[\frac1n\sum_{i=1}^n\bigl\{Y_i-g(X_i)\bigr\}^2+\lambda\|g\|_{\mathcal H_k}^2\right].
\end{equation}

\begin{proposition}[Exact risk comparison with KRR]\label{prop:krr-matched}
	For each fixed $\lambda>0$ and every $D_n$,~\eqref{eq:krr-estimator} has unique minimizer $\widehat f_{\mathrm{KRR},\lambda,n}(x;D_n)=k_n(x)^\top(\mathbf K_n+n\lambda I_n)^{-1}\mathbf Y$, with excess risk
	\begin{equation}\label{eq:krr-excess-risk}
		\mathcal E_{\mathcal T,n}(\widehat f_{\mathrm{KRR},\lambda,n})
		=(n\lambda-\sigma^2)^2\,\mathbb E_{\mathbf X,X}\!\left[
		k_n(X)^\top(\mathbf K_n+n\lambda I_n)^{-2}(\mathbf K_n+\sigma^2I_n)^{-1}k_n(X)\right],
	\end{equation}
	which is zero at $\lambda^\star=\sigma^2/n$ and positive for $\lambda\ne\lambda^\star$. Hence, for any $\widehat m_{\theta,n}\in L^2(\mathcal T)$,
	\[
		R_{\mathcal T}(\widehat f_{\mathrm{KRR},\lambda,n})-R_{\mathcal T}(\widehat m_{\theta,n})
		=\mathcal E_{\mathcal T,n}(\widehat f_{\mathrm{KRR},\lambda,n})-\varepsilon_{\mathrm{impl},n}^2.
	\]
\end{proposition}

Here $\widehat f_{\mathrm{KRR},\lambda^\star,n}=m_{\mathcal T,n}$ at the oracle penalty $\lambda^\star$, whereas in practice $\lambda^\star$ and the kernel parameters are generally unknown and must be fixed or tuned on $D_n$ as in Remark~\ref{rem:linear-ridge}.

\paragraph{Piecewise-constant class ($C_n(\mathcal F_{\mathrm{tree},n})>0$).}
Consider next the piecewise-constant class $\mathcal F_{\mathrm{tree},n}$ in~\eqref{eq:rect-piecewise-class} on $[0,1]^d$ with at most $J_n\ge1$ intervals per coordinate.

\begin{assumption}[Covariate density lower bound]\label{ass:gp-slices}
The covariate distribution $P_X$ on $[0,1]^d$ has a Lebesgue density satisfying $p_X(x)\ge p_{\min}>0$.
\end{assumption}

Assumption~\ref{ass:gp-slices} is a standard nondegeneracy condition on $P_X$, and $\mathcal F_{\mathrm{tree},n}$ restricts only $J_n$, allowing split locations and leaf values to depend arbitrarily on $D_n$. Here $m_{\mathcal T,n}(x;D_n)$ is nonlinear in $x$, and approximating $m_{\mathcal T,n}$ in $\mathcal F_{\mathrm{tree},n}$ incurs positive error; the next theorem bounds this error and the resulting risk difference.

\begin{theorem}[Approximation error of $\mathcal F_{\mathrm{tree},n}$]\label{thm:gp-tree-gap}
	Under Assumption~\ref{ass:gp-slices},
	\[
		C_n(\mathcal F_{\mathrm{tree},n})\ge G_{\mathrm{GP,tree},n}
		:=p_{\min}\bigl\{1-(1-p_{\min}/2)^n\bigr\}\,
		\frac{\tau^4e^{-d/\ell^2}}{\ell^4(\tau^2+\sigma^2)}\,
		\frac{(3c_0-1)J_n+1}{41472\,J_n^3}>0,
	\]
	where $c_0=1-\sqrt{2/\pi}\,e^{-1/2}>1/2$; for $P_X=\mathrm{Unif}([0,1]^d)$ with $p_{\min}=1$,
	\begin{equation}\label{eq:sharp-step-order}
		G_{\mathrm{GP,tree},n}\le C_n(\mathcal F_{\mathrm{tree},n})\le\frac{d\tau^2}{12\ell^2J_n^2}.
	\end{equation}
	Hence, for any $\widehat m_{\theta,n}\in L^2(\mathcal T)$ and $\widehat f_n\in L^2(\mathcal T)$ satisfying Assumption~\ref{ass:competitor-class} for $\mathcal F_{\mathrm{tree},n}$,
	\[
		R_{\mathcal T}(\widehat f_n)-R_{\mathcal T}(\widehat m_{\theta,n})
		\ge G_{\mathrm{GP,tree},n}-\varepsilon_{\mathrm{impl},n}^2.
	\]
\end{theorem}

For fixed $(d,\tau,\ell,\sigma^2,p_{\min})$, $G_{\mathrm{GP,tree},n}$ increases strictly with $n$ when $J_n$ is fixed and decays at rate $J_n^{-2}$ as $n,J_n\to\infty$. Under $P_X=\mathrm{Unif}([0,1]^d)$, evaluating $m_{\mathcal T,n}$ at the cell centers of a regular $J_n^d$ grid gives the upper bound in~\eqref{eq:sharp-step-order}, which matches the $J_n^{-2}$ rate of $G_{\mathrm{GP,tree},n}$; hence $C_n(\mathcal F_{\mathrm{tree},n})\asymp J_n^{-2}$ as $n,J_n\to\infty$ for fixed $(d,\tau,\ell,\sigma^2)$.

\paragraph{Implementation error: kernel attention and finite pretraining.}
We bound $\varepsilon_{\mathrm{impl},n}^2$ in terms of the approximation error in representing $m_{\mathcal T,n}$, the estimation error from $N_{\mathrm{ep}}$ pretraining episodes, and the optimization tolerance. An $(L+1)$-layer transformer with unnormalized kernel self-attention \citep{Cheng2024FunctionalGD,Kang2026Posterior} admits a predictor $m_{L,n}^\star(x;D_n)$ satisfying, for every $L\ge0$,
\[
\bigl\|m_{L,n}^\star-m_{\mathcal T,n}\bigr\|_{L^2(\mathcal T)}^2
\le\tau^2\left(\frac{n\tau^2}{n\tau^2+\sigma^2}\right)^{\!2L}.
\]

Both $m_{\mathcal T,n}$ in~\eqref{eq:gp-ideal-predictive} and $m_{L,n}^\star$ depend on $(\tau,\ell,\sigma^2)$ only through $(\ell,\sigma^2/\tau^2)$. Let $\widehat m_{\theta,n}(x;D_n)$ denote the corresponding $(L+1)$-layer predictor for $\theta=(s,\nu)\in\Theta=[\ell_-,\ell_+]\times[\nu_-,\nu_+]\subset(0,\infty)^2$. For the unit-variance kernel with length scale $s$, write $\mathbf R_s$ for the Gram matrix and $k_s$ for the query vector. Starting from zero, apply $L$ Richardson steps to $(\mathbf R_s+\nu I_n)a=\mathbf Y$ with step size $1/(n+\nu)$ and return $k_s^\top a$. At $\theta=(\ell,\sigma^2/\tau^2)$ this gives $m_{L,n}^\star$. Across $N_{\mathrm{ep}}\ge1$ pretraining episodes of context size $n_e\equiv n$, we estimate $\theta$ using the empirical squared loss $\widehat{\mathcal L}_{N_{\mathrm{ep}}}(\theta)=N_{\mathrm{ep}}^{-1}\sum_{e=1}^{N_{\mathrm{ep}}}\{Y^{(e)}-\widehat m_{\theta,n}(X^{(e)};D_n^{(e)})\}^2$ in~\eqref{eq:empirical-pretraining-loss}.

\begin{theorem}[Finite pretraining of kernel-attention predictors]\label{erm:thm:gp}
Suppose $(\ell,\sigma^2/\tau^2)\in\Theta$, and let $\widehat\theta\in\Theta$ be a measurable estimator satisfying $\widehat{\mathcal L}_{N_{\mathrm{ep}}}(\widehat\theta)\le\min_{\theta\in\Theta}\widehat{\mathcal L}_{N_{\mathrm{ep}}}(\theta)+\epsilon_{\mathrm{opt}}$ with deterministic optimization error $\epsilon_{\mathrm{opt}}\ge0$. Then
\begin{equation}\label{erm:eq:bound}
\varepsilon_{\mathrm{impl},n}^2
=\bigl\|\widehat m_{\widehat\theta,n}-m_{\mathcal T,n}\bigr\|_{L^2(\mathcal T)}^2
\le 3\tau^2\left(\frac{n\tau^2}{n\tau^2+\sigma^2}\right)^{\!2L}
+\frac{48H_n}{N_{\mathrm{ep}}}\bigl\{\log(A_nN_{\mathrm{ep}})+3/2\bigr\}
+2\epsilon_{\mathrm{opt}},
\end{equation}
where $A_n,H_n>0$ depend only on $(n,d,\tau^2,\sigma^2,\Theta)$, with $A_n=O(n^2)$ and $H_n=n^{o(1)}$ as $n\to\infty$.
\end{theorem}

With Theorem~\ref{thm:gp-tree-gap},~\eqref{erm:eq:bound} gives conditions for uniform risk improvement over $\mathcal F_{\mathrm{tree},n}$.

\begin{corollary}[Sufficient depth and pretraining episodes for risk improvement]\label{erm:cor:trees}
Under Assumption~\ref{ass:gp-slices} and the conditions of Theorem~\ref{erm:thm:gp}, if
\begin{align}
  L&\ge\left\lceil\frac{\log(18\tau^2/G_{\mathrm{GP,tree},n})}{2\log\{1+\sigma^2/(n\tau^2)\}}\right\rceil,\notag\\
  N_{\mathrm{ep}}&\ge\left\lceil\frac{576H_n}{G_{\mathrm{GP,tree},n}}\log\!\left(\frac{576e^{3/2}A_nH_n}{G_{\mathrm{GP,tree},n}}\right)\right\rceil,
  \qquad \epsilon_{\mathrm{opt}}\le\frac{G_{\mathrm{GP,tree},n}}{12},\label{erm:eq:budget}
\end{align}
then, for every $\widehat f_n\in L^2(\mathcal T)$ satisfying Assumption~\ref{ass:competitor-class} for $\mathcal F_{\mathrm{tree},n}$,
\[
R_{\mathcal T}(\widehat f_n)-R_{\mathcal T}(\widehat m_{\widehat\theta,n})
\ge\frac{1}{2}G_{\mathrm{GP,tree},n}>0.
\]
\end{corollary}

For fixed $(d,\tau,\ell,\sigma^2,p_{\min})$ and $\Theta$, since $G_{\mathrm{GP,tree},n}^{-1}=O(J_n^2)$, $A_n=O(n^2)$, $H_n=n^{o(1)}$, and $[\log\{1+\sigma^2/(n\tau^2)\}]^{-1}=O(n)$, the depth and pretraining-episode requirements in~\eqref{erm:eq:budget} can be satisfied with $L=O\{n(1+\log J_n)\}$ and $N_{\mathrm{ep}}=O\{n^{o(1)}J_n^2(1+\log J_n)\}$. By~\eqref{eq:competitor-excess-decomposition} and~\eqref{eq:matched-implemented-risk}, achieving $R_{\mathcal T}(\widehat m_{\widehat\theta,n})<R_{\mathcal T}(\widehat f_n)$ for a specific estimator $\widehat f_n$ in $\mathcal F_{\mathrm{tree},n}$ requires only $\varepsilon_{\mathrm{impl},n}^2<\mathcal E_{\mathcal T,n}(\widehat f_n)$ and can hold with smaller $L$ and $N_{\mathrm{ep}}$ than in~\eqref{erm:eq:budget}.

\subsubsection[Prior Mismatch: Mean, Kernel, and Noise Variance]{Prior Mismatch: Mean, Kernel, and Noise Variance}\label{sec:erm-gp-example}
We now allow $\Pi\ne\mathcal T$. Suppose that under $\Pi$, $X_1,\ldots,X_n,X\stackrel{\mathrm{iid}}{\sim}P_X$, $f\sim\mathrm{GP}(\mu_\Pi,k_\Pi)$, and $\epsilon_1,\ldots,\epsilon_n,\epsilon\stackrel{\mathrm{iid}}{\sim}N(0,\sigma_\Pi^2)$ are mutually independent, where $\mu_\Pi\in L^2(P_X)$, $\sigma_\Pi^2>0$, and $k_\Pi$ is a continuous positive-semidefinite kernel on $[0,1]^d\times[0,1]^d$. Write $\mathbf K_{\Pi,n}=(k_\Pi(X_i,X_j))_{i,j=1}^n$, $k_{\Pi,n}(x)=(k_\Pi(X_i,x))_{i=1}^n$, and $\mu_{\Pi,n}=(\mu_\Pi(X_i))_{i=1}^n$. The pretraining and deployment posterior means are
	\begin{align*}
		m_{\Pi,n}(x;D_n) &= \mu_\Pi(x)+w_{\Pi,n}(x)^\top(\mathbf Y-\mu_{\Pi,n}),\\
		m_{\mathcal T,n}(x;D_n) &= w_{\mathcal T,n}(x)^\top\mathbf Y,
	\end{align*}
	where $w_{\Pi,n}(x) = (\mathbf K_{\Pi,n}+\sigma_\Pi^2 I_n)^{-1}k_{\Pi,n}(x)$ and $w_{\mathcal T,n}(x) = (\mathbf K_n+\sigma^2 I_n)^{-1}k_n(x)$. This gives
\begin{align}
  \varepsilon_{\mathrm{prior},n}^2
  &=\mathbb E_{\mathbf X,X}\!\left[\bigl\{\mu_\Pi(X)-w_{\Pi,n}(X)^\top\mu_{\Pi,n}\bigr\}^2\right]\notag\\
  &\quad+\mathbb E_{\mathbf X,X}\!\left[\bigl\{w_{\Pi,n}(X)-w_{\mathcal T,n}(X)\bigr\}^\top(\mathbf K_n+\sigma^2 I_n)\bigl\{w_{\Pi,n}(X)-w_{\mathcal T,n}(X)\bigr\}\right].\label{eq:gp-general-mismatch}
\end{align}
Equation~\eqref{eq:gp-general-mismatch} decomposes $\varepsilon_{\mathrm{prior},n}^2$ into two terms:
\begin{itemize}[leftmargin=*]
	\item \emph{Prior-mean mismatch.} The first term is zero when $\mu_\Pi=0$ in $L^2(P_X)$ and is $O(n^{-1})$ as $n\to\infty$ whenever $\mu_\Pi\in\mathcal H_{k_\Pi}$.
	\item \emph{Kernel and noise-variance mismatch.} The second term is positive whenever $w_{\Pi,n}(X)\ne w_{\mathcal T,n}(X)$ with positive probability (for example, when $k_\Pi=k$ with $\sigma_\Pi^2\ne\sigma^2$, or under Assumption~\ref{ass:gp-slices} when $k_\Pi$ is a squared-exponential kernel with a different length scale). If $k_\Pi$ omits structure present under $k$ (such as a linear kernel omitting nonlinearity or an additive kernel for $d\ge2$ omitting interactions), $m_{\Pi,n}$ cannot learn this structure from $D_n$ for any $n$. More generally, under Assumption~\ref{ass:gp-slices}, $\varepsilon_{\mathrm{prior},n}^2$ remains bounded away from zero uniformly in $n\ge1$ whenever $\mathcal H_{k_\Pi}$ is not dense in $L^2(P_X)$.
\end{itemize}

Specifically, under noise-variance mismatch ($\mu_\Pi\equiv0$, $k_\Pi=k$, $\sigma_\Pi^2\ne\sigma^2$), the next proposition gives the exact form and an upper bound for $\varepsilon_{\mathrm{prior},n}^2$.

\begin{proposition}[Prior-mismatch error under noise-variance mismatch]\label{prop:erm-gp-example}
	Suppose $\mu_\Pi\equiv0$, $k_\Pi=k$, and $\sigma_\Pi^2\ne\sigma^2$. Then
	\begin{align}
	  0<\varepsilon_{\mathrm{prior},n}^2
	  &=(\sigma_\Pi^2-\sigma^2)^2\,\mathbb E_{\mathbf X,X}\!\left[
	  k_n(X)^\top(\mathbf K_n+\sigma_\Pi^2 I_n)^{-2}(\mathbf K_n+\sigma^2 I_n)^{-1}k_n(X)\right]\notag\\
	  &\le\frac{\tau^2(\sigma_\Pi^2-\sigma^2)^2}{\sigma_\Pi^4}.\label{eq:erm-gp-mismatch}
	\end{align}
\end{proposition}
By Lemma~\ref{lem:risk-comparison}(ii), Theorem~\ref{thm:gp-tree-gap}, and~\eqref{eq:erm-gp-mismatch}, under Assumption~\ref{ass:gp-slices}, $\widehat m_{\theta,n}$ achieves uniformly smaller risk over $\mathcal F_{\mathrm{tree},n}$ whenever $\varepsilon_{\mathrm{impl},n}+\tau|\sigma_\Pi^2-\sigma^2|/\sigma_\Pi^2<\sqrt{G_{\mathrm{GP,tree},n}}$. Conversely, when noise-variance mismatch is large enough that $(\varepsilon_{\mathrm{prior},n}-\varepsilon_{\mathrm{impl},n})_+^2>\mathcal E_{\mathcal T,n}(\widehat f_n)$ in~\eqref{eq:erm-task-margin}, a specific estimator $\widehat f_n$ (such as $\widehat f_{\mathrm{KRR},\lambda,n}$ or a tree estimator) achieves smaller risk.

\subsection[Smooth Nonparametric Regression]{Smooth Nonparametric Regression}\label{sec:smooth-regression}
Fix $d\ge1$, $n\ge1$, and $\sigma^2>0$, let $X_1,\ldots,X_n,X\stackrel{\mathrm{iid}}{\sim}P_X$ on $[0,1]^d$, and write $\mathbf X=(X_1,\ldots,X_n)^\top$, $\mathbf Y=(Y_1,\ldots,Y_n)^\top$, and $D_n=(\mathbf X,\mathbf Y)$. Consider the model
\[
  f\sim\mathcal T,\qquad
  Y_i=f(X_i)+\epsilon_i\quad(i=1,\ldots,n),\qquad
  Y=f(X)+\epsilon,
\]
where $f$ is a random regression function on $[0,1]^d$ independent of $(\mathbf X,X)$, $\mathcal T$ denotes the distribution of $f$ and the corresponding deployment task distribution, and $\epsilon_1,\ldots,\epsilon_n,\epsilon\stackrel{\mathrm{iid}}{\sim}N(0,\sigma^2)$ are independent of $(f,\mathbf X,X)$. Fix smoothness $\alpha>0$ and radius $B>0$, and suppose $f$ belongs almost surely to the $\alpha$-H\"older ball \citep{Stone1982Optimal,SchmidtHieber2020Regression}
\begin{equation}\label{eq:holder-ball}
  \mathcal H^\alpha(B)
  =\left\{g\in C^m([0,1]^d):
  \max_{|\gamma|\le m}\|\partial^\gamma g\|_\infty\le B,\;
  \max_{|\gamma|=m}\sup_{x\ne x'}\frac{|\partial^\gamma g(x)-\partial^\gamma g(x')|}{\|x-x'\|_2^{\alpha-m}}\le B\right\},
\end{equation}
where $m=\lceil\alpha\rceil-1\in\mathbb Z_{\ge0}$ denotes the largest integer strictly less than $\alpha$ and $\gamma=(\gamma_1,\ldots,\gamma_d)\in\mathbb Z_{\ge0}^d$ has order $|\gamma|=\gamma_1+\cdots+\gamma_d$.

The posterior mean is $m_{\mathcal T,n}(x;D_n)=\mathbb E_{\mathcal T}[f(x)\mid D_n]$, with $m_{\mathcal T,n}(\cdot;D_n)\in\mathcal H^\alpha(B)$ almost surely. Section~\ref{sec:smooth-matched} compares $\widehat m_{\theta,n}$ under prior matching with tree ensembles and ReLU networks, and bounds $\varepsilon_{\mathrm{impl},n}^2$; Section~\ref{sec:smooth-mismatch} analyzes prior mismatch.

\subsubsection[Prior Matching: Tree Ensembles and ReLU Networks]{Prior Matching: Tree Ensembles and ReLU Networks}\label{sec:smooth-matched}
Throughout Section~\ref{sec:smooth-matched}, assume prior matching ($\Pi=\mathcal T$).

\paragraph{Piecewise-constant class ($C_n(\mathcal F_{\mathrm{tree},n})>0$).}
Consider the piecewise-constant class $\mathcal F_{\mathrm{tree},n}$ in~\eqref{eq:rect-piecewise-class} on $[0,1]^d$ with at most $J_n\ge1$ intervals per coordinate. Write $x=(x_1,x_{-1})\in[0,1]\times[0,1]^{d-1}$ (omitting $x_{-1}$ and integrals over $[0,1]^{d-1}$ when $d=1$) and $\partial_1=\partial/\partial x_1$.

\begin{assumption}[Nonzero posterior slope]\label{ass:smooth-trees}
Assume $\alpha>1$ and, for some $a_1>0$,
\[
p_{1,n}:=\mathbb E_{\mathcal T}\!\left[\int_{[0,1]^{d-1}}\mathbf 1\bigl\{|\partial_1 m_{\mathcal T,n}(1/2,x_{-1};D_n)|\ge 2a_1\bigr\}\,\mathrm dx_{-1}\right]>0.
\]
\end{assumption}

Assumption~\ref{ass:smooth-trees} is a nondegeneracy condition requiring $m_{\mathcal T,n}$ to have nonzero slope along $x_1$ with positive probability, with $x_1$ and $1/2$ chosen for concreteness. The next proposition bounds the approximation error and the resulting risk difference.

\begin{proposition}[Approximation error of $\mathcal F_{\mathrm{tree},n}$]\label{prop:smooth-tree-comparison}
Under Assumptions~\ref{ass:gp-slices} and~\ref{ass:smooth-trees},
\begin{equation}\label{eq:smooth-tree-margin}
  C_n(\mathcal F_{\mathrm{tree},n})\ge G_{\mathrm{smooth,tree},n}:=\frac{p_{\min}\,p_{1,n} a_1^2 h_1^3}{12J_n^2}>0,
\end{equation}
where $h_1=\min\bigl\{1,\,2(a_1/B)^{1/(\min\{\alpha,2\}-1)}\bigr\}$. Hence, for any $\widehat m_{\theta,n}\in L^2(\mathcal T)$ and $\widehat f_n\in L^2(\mathcal T)$ satisfying Assumption~\ref{ass:competitor-class} for $\mathcal F_{\mathrm{tree},n}$,
\[
  R_{\mathcal T}(\widehat f_n)-R_{\mathcal T}(\widehat m_{\theta,n})
  \ge G_{\mathrm{smooth,tree},n}-\varepsilon_{\mathrm{impl},n}^2.
\]
\end{proposition}

For a fixed $a_1>0$, $G_{\mathrm{smooth,tree},n}$ in~\eqref{eq:smooth-tree-margin} depends on $n$ only through $p_{1,n}$ and $J_n$: when $\inf_{n\ge1}p_{1,n}>0$, $G_{\mathrm{smooth,tree},n}$ stays bounded away from zero across $n$ for fixed $J_n$ and decays at rate $J_n^{-2}$ as $n,J_n\to\infty$.

\paragraph{Piecewise-affine class ($C_n(\mathcal F_{\mathrm{ReLU},n})>0$).}
Consider next, for deterministic integers $L_n,w_{1,n},\ldots,w_{L_n,n}\ge1$ with $w_{0,n}=d$, the feedforward ReLU network class on $[0,1]^d$ \citep{SchmidtHieber2020Regression},
\[
  \mathcal F_{\mathrm{ReLU},n}
  =\Bigl\{g\in C([0,1]^d):\;
  g(x)=W_{L_n+1}(\phi_{L_n}\circ\cdots\circ\phi_1)(x)+b_{L_n+1}\Bigr\},
\]
over $W_l\in\mathbb R^{w_{l,n}\times w_{l-1,n}}$ and $b_l\in\mathbb R^{w_{l,n}}$ for $l=1,\ldots,L_n$, $W_{L_n+1}\in\mathbb R^{1\times w_{L_n,n}}$, and $b_{L_n+1}\in\mathbb R$, where $\phi_l(u)=(W_l u+b_l)_+$ acts componentwise. Along each coordinate slice, every $g\in\mathcal F_{\mathrm{ReLU},n}$ is continuous and piecewise affine on at most $P_n=\prod_{l=1}^{L_n}(w_{l,n}+1)$ intervals \citep{Safran2017DepthWidth,Yarotsky2017ErrorBounds}. Write $\partial_{11}=\partial^2/\partial x_1^2$.

\begin{assumption}[Nonzero posterior curvature]\label{ass:relu-curvature}
Assume $\alpha>2$ and, for some $a_2>0$,
\[
p_{2,n}:=\mathbb E_{\mathcal T}\!\left[\int_{[0,1]^{d-1}}\mathbf 1\bigl\{|\partial_{11} m_{\mathcal T,n}(1/2,x_{-1};D_n)|\ge 2a_2\bigr\}\,\mathrm dx_{-1}\right]>0.
\]
\end{assumption}

Similarly to Assumption~\ref{ass:smooth-trees}, Assumption~\ref{ass:relu-curvature} is a second-order nondegeneracy condition requiring $m_{\mathcal T,n}$ to have nonzero second derivative along $x_1$ with positive probability. The next proposition bounds the approximation error and the resulting risk difference.

\Needspace{4\baselineskip}
\begin{proposition}[Approximation error of $\mathcal F_{\mathrm{ReLU},n}$]\label{prop:relu-risk-comparison}
Under Assumptions~\ref{ass:gp-slices} and~\ref{ass:relu-curvature},
\begin{equation}\label{eq:relu-class-margin}
  C_n(\mathcal F_{\mathrm{ReLU},n})\ge G_{\mathrm{smooth,ReLU},n}:=\frac{p_{\min}\,p_{2,n} a_2^2 h_2^5}{720\,P_n^4}>0,
\end{equation}
where $h_2=\min\bigl\{1,\,2(a_2/B)^{1/(\min\{\alpha,3\}-2)}\bigr\}$. Hence, for any $\widehat m_{\theta,n}\in L^2(\mathcal T)$ and $\widehat f_n\in L^2(\mathcal T)$ satisfying Assumption~\ref{ass:competitor-class} for $\mathcal F_{\mathrm{ReLU},n}$,
\[
  R_{\mathcal T}(\widehat f_n)-R_{\mathcal T}(\widehat m_{\theta,n})
  \ge G_{\mathrm{smooth,ReLU},n}-\varepsilon_{\mathrm{impl},n}^2.
\]
\end{proposition}

For a fixed $a_2>0$, $G_{\mathrm{smooth,ReLU},n}$ in~\eqref{eq:relu-class-margin} depends on $n$ only through $p_{2,n}$ and $P_n$: when $\inf_{n\ge1}p_{2,n}>0$, $G_{\mathrm{smooth,ReLU},n}$ stays bounded away from zero across $n$ for fixed $P_n$ and decays at rate $P_n^{-4}$ as $n,P_n\to\infty$.

\paragraph{Implementation error: softmax attention and finite pretraining.}
Consider a two-layer softmax-attention transformer $\widehat m_{\theta,n}(x;D_n)$ \citep{Bai2023Statisticians,Kim2024MinimaxICL,Ching2026EfficientICL}, with integer width $W\ge2$ per ReLU feed-forward layer and $[-B,B]$-clipped output. For every integer $W\ge2$, one can choose the remaining hyperparameters and a compact parameter space $\Theta\subset\mathbb R^{d_\Theta}$ so that, for a constant $C_{d,\alpha}>0$ depending only on $(d,\alpha)$,
\begin{equation}\label{eq:smooth-approximation-bound}
  \inf_{\theta\in\Theta}\bigl\|\widehat m_{\theta,n}-m_{\mathcal T,n}\bigr\|_{L^2(\mathcal T)}^2
  \le C_{d,\alpha}\,B^2\left(1+\frac{B\sqrt{n}}{\sigma}\right)^{\!2}(\log W)^{-2\alpha/d}.
\end{equation}

Across $N_{\mathrm{ep}}\ge1$ pretraining episodes of context size $n_e\equiv n$, we estimate $\theta\in\Theta$ using the empirical squared loss $\widehat{\mathcal L}_{N_{\mathrm{ep}}}(\theta)$ in~\eqref{eq:empirical-pretraining-loss} (as in Section~\ref{sec:gp-tree-gap}); the next theorem bounds the resulting squared implementation error.

\begin{theorem}[Finite pretraining of softmax-attention predictors]\label{thm:smooth-pretraining}
Let $\widehat\theta\in\Theta$ be a measurable estimator with $\widehat{\mathcal L}_{N_{\mathrm{ep}}}(\widehat\theta)\le\min_{\theta\in\Theta}\widehat{\mathcal L}_{N_{\mathrm{ep}}}(\theta)+\epsilon_{\mathrm{opt}}$ for deterministic $\epsilon_{\mathrm{opt}}\ge0$. Then
\begin{align}
  \varepsilon_{\mathrm{impl},n}^2
  =\bigl\|\widehat m_{\widehat\theta,n}-m_{\mathcal T,n}\bigr\|_{L^2(\mathcal T)}^2
  &\le 3C_{d,\alpha}B^2\left(1+\frac{B\sqrt{n}}{\sigma}\right)^{\!2}(\log W)^{-2\alpha/d}\notag\\
  &\quad+\frac{25(5B^2+\sigma^2)}{N_{\mathrm{ep}}}\Bigl\{d_\Theta\log(A_\Theta N_{\mathrm{ep}})+\log 8+1\Bigr\}
  +2\epsilon_{\mathrm{opt}},\label{eq:smooth-pretraining-bound}
\end{align}
where $A_\Theta>0$ and $d_\Theta$ depend only on $(n,d,\alpha,B,\sigma^2,W)$, with $d_\Theta=O(W^2\log W)$ and $\log A_\Theta=O(\log^2 W)$ as $W\to\infty$ when the other parameters are fixed.
\end{theorem}

Unlike in Section~\ref{sec:gp-tree-gap}, where kernel attention encodes the GP kernel family and depth $L$ approximates the linear system, here two attention layers suffice to aggregate $D_n$ and the ReLU feed-forward width $W$ controls approximation accuracy over $\mathcal H^\alpha(B)$. For fixed $(n,d,\alpha,B,\sigma^2)$ and $\epsilon_{\mathrm{opt}}=0$,~\eqref{eq:smooth-pretraining-bound} with $W\asymp N_{\mathrm{ep}}^{1/3}$ yields $\varepsilon_{\mathrm{impl},n}^2=O\{(\log N_{\mathrm{ep}})^{-2\alpha/d}\}$ as $N_{\mathrm{ep}}\to\infty$. With Propositions~\ref{prop:smooth-tree-comparison} and~\ref{prop:relu-risk-comparison},~\eqref{eq:smooth-pretraining-bound} gives conditions for uniform risk improvement over $\mathcal F_{\mathrm{tree},n}$ and $\mathcal F_{\mathrm{ReLU},n}$.

\begin{corollary}[Sufficient width and pretraining episodes for risk improvement]\label{cor:smooth-dominance}
Under the conditions of Theorem~\ref{thm:smooth-pretraining} and either Proposition~\ref{prop:smooth-tree-comparison} with $(\mathcal F_n,G_n)=(\mathcal F_{\mathrm{tree},n},G_{\mathrm{smooth,tree},n})$ or Proposition~\ref{prop:relu-risk-comparison} with $(\mathcal F_n,G_n)=(\mathcal F_{\mathrm{ReLU},n},G_{\mathrm{smooth,ReLU},n})$, if
\begin{align}
  W&\ge\left\lceil\exp\!\left\{\left(\frac{9C_{d,\alpha}B^2(1+B\sqrt{n}/\sigma)^2}{G_n}\right)^{\!d/(2\alpha)}\right\}\right\rceil,
  \qquad
  \epsilon_{\mathrm{opt}}\le\frac{G_n}{24},\notag\\
  N_{\mathrm{ep}}&\ge\left\lceil
  \frac{600(5B^2+\sigma^2)}{G_n}\left\{2d_\Theta\log\!\left(\frac{600A_\Theta(5B^2+\sigma^2)d_\Theta}{G_n}\right)
  +\log 8+1\right\}\right\rceil,\label{eq:smooth-budget}
\end{align}
then, for every $\widehat f_n\in L^2(\mathcal T)$ satisfying Assumption~\ref{ass:competitor-class} for $\mathcal F_n$,
\[
  R_{\mathcal T}(\widehat f_n)-R_{\mathcal T}(\widehat m_{\widehat\theta,n})
  \ge\frac{1}{2}G_n>0.
\]
\end{corollary}

For fixed $(d,\alpha,B,\sigma^2,p_{\min})$ and $a_1>0$ with $\inf_{n\ge1}p_{1,n}>0$ (respectively, $a_2>0$ with \mbox{$\inf_{n\ge1}p_{2,n}>0$}), provided that $\epsilon_{\mathrm{opt}}\le G_n/24$,~\eqref{eq:smooth-budget} can be satisfied with $W,\allowbreak N_{\mathrm{ep}}=\exp\{O((\sqrt n\,J_n)^{d/\alpha})\}$ over $\mathcal F_{\mathrm{tree},n}$ and $W,\allowbreak N_{\mathrm{ep}}=\exp\{O((\sqrt n\,P_n^2)^{d/\alpha})\}$ over $\mathcal F_{\mathrm{ReLU},n}$. This exponential scaling reflects the $\|\cdot\|_\infty$-covering number of $\mathcal H^\alpha(B)$. By contrast, when $\mathcal T$ is supported on a subset of $\mathcal H^\alpha(B)$ with a polynomial $\|\cdot\|_\infty$-covering number and the architecture is adapted accordingly, widths and pretraining sample sizes polynomial in $n$ and $G_n^{-1}$ suffice for uniform risk improvement provided that $\epsilon_{\mathrm{opt}}\le G_n/24$. Finally, as in Section~\ref{sec:gp-tree-gap}, for a specific estimator $\widehat f_n$ in $\mathcal F_n$, $R_{\mathcal T}(\widehat m_{\widehat\theta,n})<R_{\mathcal T}(\widehat f_n)$ can hold with smaller $W$ and $N_{\mathrm{ep}}$ than in~\eqref{eq:smooth-budget} (see~\eqref{eq:competitor-excess-decomposition} and~\eqref{eq:matched-implemented-risk}).

\subsubsection[Prior Mismatch: Coupled Priors and Risk Reversals]{Prior Mismatch: Coupled Priors and Risk Reversals}\label{sec:smooth-mismatch}
We now allow $\Pi\ne\mathcal T$ with $m_{\Pi,n}\in L^2(\mathcal T)$ and first bound $\varepsilon_{\mathrm{prior},n}$ under a coupling of $(\mathcal T,\Pi)$.

\begin{proposition}[Prior-mismatch error under coupled priors]\label{prop:smooth-prior-coupling}
Suppose pretraining and deployment follow the regression model in Section~\ref{sec:smooth-regression} with the same covariate distribution $P_X$ and Gaussian noise variance $\sigma^2$, and $(\mathcal T,\Pi)$ admit a coupling $(f_{\mathcal T},f_\Pi)$ on $\mathcal H^\alpha(B)$ with $\|f_{\mathcal T}-f_\Pi\|_\infty\le\eta$ almost surely for some $\eta\ge0$. Then
\begin{equation}\label{eq:smooth-mismatch-robust}
  \varepsilon_{\mathrm{prior},n}\le\eta\left(1+\frac{B\sqrt{n}}{\sigma}\right).
\end{equation}
\end{proposition}

The approximation lower bounds~\eqref{eq:smooth-tree-margin} and~\eqref{eq:relu-class-margin} continue to hold when $\Pi\ne\mathcal T$ under Assumption~\ref{ass:gp-slices} and Assumption~\ref{ass:smooth-trees} or~\ref{ass:relu-curvature}. For either class $\mathcal F_n$ with its lower bound $G_n$, when prior mismatch and implementation error are small enough that $\varepsilon_{\mathrm{impl},n}+\eta(1+B\sqrt{n}/\sigma)<\sqrt{G_n}$ under Proposition~\ref{prop:smooth-prior-coupling}, by Lemma~\ref{lem:risk-comparison}(ii), any $\widehat m_{\theta,n}\in L^2(\mathcal T)$ achieves uniformly smaller risk over $\mathcal F_n$. Conversely, for any $\widehat f_n\in L^2(\mathcal T)$, when prior mismatch is large enough that $\varepsilon_{\mathrm{prior},n}>\varepsilon_{\mathrm{impl},n}+\sqrt{\mathcal E_{\mathcal T,n}(\widehat f_n)}$, by~\eqref{eq:erm-task-margin}, $\widehat f_n$ achieves smaller risk than $\widehat m_{\theta,n}$.

To illustrate this reversal for $\mathcal F_{\mathrm{tree},n}$ and $\mathcal F_{\mathrm{ReLU},n}$, consider $d=1$ and partition $[0,1]$ into $J_n\ge1$ equal subintervals $I_1,\ldots,I_{J_n}$ with midpoints $t_j=(j-1/2)/J_n$. Let $\bar Y_j=N_j^{-1}\sum_{i:X_i\in I_j}Y_i$ denote the sample mean on $I_j$ when $N_j=\sum_{i=1}^n\mathbf 1\{X_i\in I_j\}>0$ ($\bar Y_j=0$ if $N_j=0$), and define the piecewise-constant bin-average estimator and width-$J_n$ single-hidden-layer ReLU network ($L_n=1$, $w_{1,n}=J_n$) by
\begin{align*}
  \widehat f_{\mathrm{tree},J_n,n}(x;D_n)
  &=\sum_{j=1}^{J_n}\bar Y_j\mathbf 1\{x\in I_j\}\in\mathcal F_{\mathrm{tree},n},\\
  \widehat f_{\mathrm{ReLU},J_n,n}(x;D_n)
  &=\bar Y_1+J_n\sum_{j=1}^{J_n-1}(\bar Y_{j+1}-\bar Y_j)\bigl\{(x-t_j)_+-(x-t_{j+1})_+\bigr\}\in\mathcal F_{\mathrm{ReLU},n},
\end{align*}
where $\widehat f_{\mathrm{ReLU},J_n,n}$ linearly interpolates $\{(t_j,\bar Y_j)\}_{j=1}^{J_n}$ and is constant outside $[t_1,t_{J_n}]$. The next proposition bounds their excess risks.

\Needspace{4\baselineskip}
\begin{proposition}[Excess risks of bin-average and ReLU estimators]\label{prop:erm-smooth-examples}
For $d=1$, $\alpha\ge1$, $P_X=\mathrm{Unif}([0,1])$, $J_n\ge1$, and $\widehat f_n\in\{\widehat f_{\mathrm{tree},J_n,n},\widehat f_{\mathrm{ReLU},J_n,n}\}$,
\begin{equation}\label{eq:smooth-mismatch-excess}
  \mathcal E_{\mathcal T,n}(\widehat f_n)
  \le V_{n,J_n}:=\frac{9B^2}{4J_n^2}+\frac{2\sigma^2 J_n}{n+1}+B^2e^{-n/J_n}.
\end{equation}
\end{proposition}

Combining~\eqref{eq:smooth-mismatch-excess} with~\eqref{eq:erm-task-margin} gives $R_{\mathcal T}(\widehat m_{\theta,n})-R_{\mathcal T}(\widehat f_n)\ge(\varepsilon_{\mathrm{prior},n}-\varepsilon_{\mathrm{impl},n})_+^2-V_{n,J_n}$ for any $\widehat m_{\theta,n}\in L^2(\mathcal T)$. For fixed $(B,\sigma^2)$, taking $J_n=\lceil n^{1/3}\rceil$ yields $V_{n,J_n}=O(n^{-2/3})\to0$ as $n\to\infty$. Thus, if $\inf_{n\ge1}\varepsilon_{\mathrm{prior},n}>0$ and $\varepsilon_{\mathrm{impl},n}=o(1)$, both $\widehat f_{\mathrm{tree},J_n,n}$ and $\widehat f_{\mathrm{ReLU},J_n,n}$ achieve smaller risk than $\widehat m_{\theta,n}$ for all sufficiently large $n$.

\section[Numerical Studies]{Numerical Studies}\label{sec:numerical-experiments}
We conduct simulation studies to examine the risk comparisons developed in Sections~\mbox{\ref{sec:comparative-risk}--\ref{sec:constructive-risk}}. In Section~\ref{sec:checkpoint-study}, we first compare frozen TabPFN-v2 and TabICLv2 with conventional estimators under known deployment distributions. In Sections~\ref{sec:linear-experiments}--\ref{sec:smooth-experiments}, we then investigate how approximation error, estimation error, implementation error, and prior mismatch affect these comparisons in Gaussian linear, GP, and smooth nonparametric regression.

\subsection[Experimental Setup and Evaluation Criteria]{Experimental Setup and Evaluation Criteria}\label{sec:experimental-setup}
At deployment, covariates and responses follow
\[
  X_1,\ldots,X_n,X\stackrel{\mathrm{iid}}{\sim}P_X=\mathrm{Unif}([0,1]^d),\quad
  Y_i=f(X_i)+\epsilon_i\;(i=1,\ldots,n),\quad
  Y=f(X)+\epsilon,
\]
where $f\sim\mathcal T$, $(X_1,\ldots,X_n,X)$, and $\epsilon_1,\ldots,\epsilon_n,\epsilon\stackrel{\mathrm{iid}}{\sim}N(0,\sigma^2)$ are mutually independent, with $\sigma^2=0.25$. We consider the following three families of deployment distributions.
\begin{itemize}[leftmargin=*]
\item \emph{Gaussian linear regression:} $d=5$ and $f(x)=x^\top\beta$ with $\beta\sim N_5(0,I_5)$.
\item \emph{Gaussian process regression:} $d=5$ unless otherwise specified, and $f\sim\mathrm{GP}(0,k)$ with squared-exponential kernel $k(x,x')=\tau^2\exp\{-\|x-x'\|_2^2/(2\ell^2)\}$, where $\tau^2=1$ and $\ell\in\{0.5,1.0\}$.
\item \emph{Smooth nonparametric regression:} $d=1$ and $f(x)=\frac{1}{2}V x^2+0.18\sum_{j=1}^2 2^{-j}W_j\sqrt{2}\allowbreak\sin\{2\pi j(x-1/2)\}$ with independent $V\sim\mathrm{Unif}[-1.5,1.5]$ and $W_1,W_2\stackrel{\mathrm{iid}}{\sim}\mathrm{Unif}[-1,1]$.
\end{itemize}
For each $\mathcal T$, we run $M=1024$ independent replications. In each replication, we draw $f\sim\mathcal T$, generate $512$ observations $(X_1,Y_1),\ldots,(X_{512},Y_{512})$, and draw $512$ independent query points from $P_X$ shared across methods and context sizes. The context sample $D_n$ consists of the first $n$ observations for $n\in\{16,32,64,128,256,512\}$.

Under the known deployment distributions, we evaluate $m_{\mathcal T,n}(x;D_n)$ analytically in the Gaussian models and by numerical quadrature in the smooth model. For any predictor $h\in L^2(\mathcal T)$ and competing estimator $\widehat f_n\in L^2(\mathcal T)$, Lemma~\ref{lem:risk-comparison}(i) expresses their prediction-risk difference through excess risks relative to $m_{\mathcal T,n}$:
\begin{equation}\label{eq:sec6-paired-margin}
\begin{aligned}
  \mathcal E_{\mathcal T,n}(h)&=\mathbb E_{\mathcal T}\!\left[\|h(\cdot;D_n)-m_{\mathcal T,n}(\cdot;D_n)\|_{L^2(P_X)}^2\right],\\
  \Delta_{\mathrm{risk},n}(\widehat f_n,h)&:=R_{\mathcal T}(\widehat f_n)-R_{\mathcal T}(h)=\mathcal E_{\mathcal T,n}(\widehat f_n)-\mathcal E_{\mathcal T,n}(h),
\end{aligned}
\end{equation}
where $\Delta_{\mathrm{risk},n}(\widehat f_n,h)>0$ indicates that $h$ achieves smaller prediction risk than $\widehat f_n$. We evaluate~\eqref{eq:sec6-paired-margin} in two steps:
\begin{itemize}[leftmargin=*]
\item \emph{Inner integral over $P_X$.} Within each replication, we compute the squared $L^2(P_X)$ norm in closed form when possible, as for linear and single-tree predictors, and otherwise approximate it by Monte Carlo averaging over the $512$ query points, as for tree ensembles, fitted neural networks, and frozen pretrained models. If either predictor in a pair requires Monte Carlo integration, we evaluate both on the same query points.
\item \emph{Outer expectation over $\mathcal T$.} We average the integrated squared errors and their paired differences over the $M=1024$ replications to obtain $\widehat{\mathcal E}_{\mathcal T,n}(h)$ and $\widehat\Delta_{\mathrm{risk},n}(\widehat f_n,h)$, respectively.
\end{itemize}

Unless otherwise stated, all empirical risk comparisons refer to point estimates at the reported parameter values.

\subsection[Frozen Pretrained Models]{Frozen Pretrained Models}\label{sec:checkpoint-study}
We first evaluate frozen TabPFN-v2 \citep{Hollmann2025TabPFN} and TabICLv2 \citep{Qu2026TabICLv2} models. For each context sample $D_n$, we compare them with four estimators tuned by three-fold cross-validation. These include random forests \citep[CV-RF;][]{Breiman2001RandomForests}, XGBoost \citep[CV-XGBoost;][]{Chen2016XGBoost}, and a ReLU multilayer perceptron (CV-MLP), as well as ridge regression without an intercept (CV-Ridge) in the linear model and kernel ridge regression (CV-KRR) in the GP and smooth models.

\begin{figure}[t]
\centering
\subfloat[Gaussian linear ($d=5$)]{%
  \includegraphics[width=0.485\textwidth]{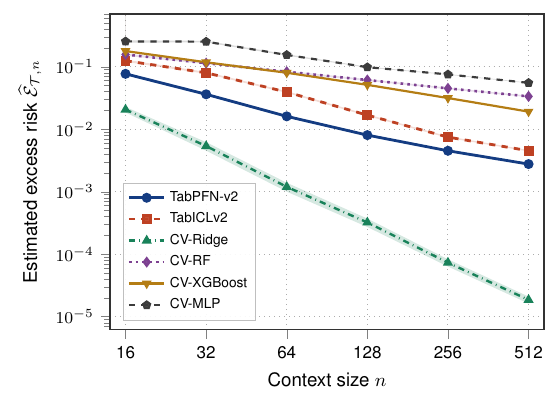}}\hfill
\subfloat[Gaussian process ($d=5,\;\ell=0.5$)]{%
  \includegraphics[width=0.485\textwidth]{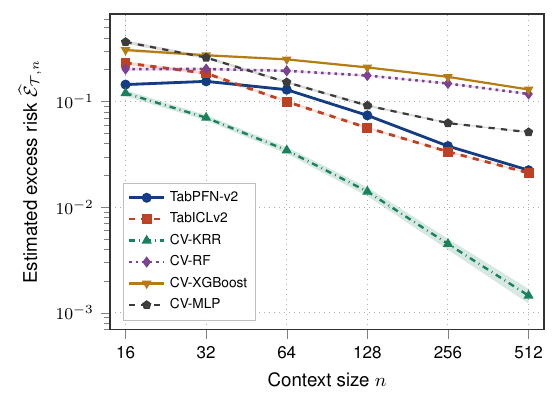}}\\[6pt]
\subfloat[Gaussian process ($d=5,\;\ell=1.0$)]{%
  \includegraphics[width=0.485\textwidth]{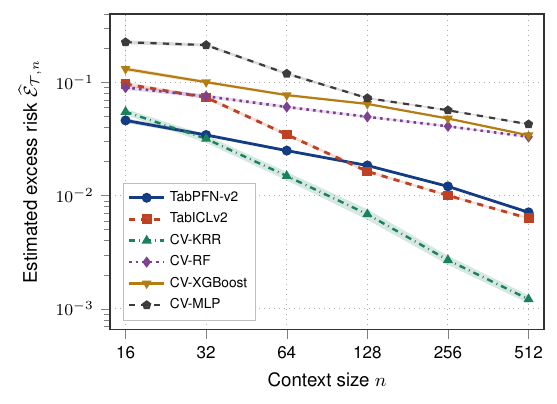}}\hfill
\subfloat[Smooth non-Gaussian ($d=1$)]{%
  \includegraphics[width=0.485\textwidth]{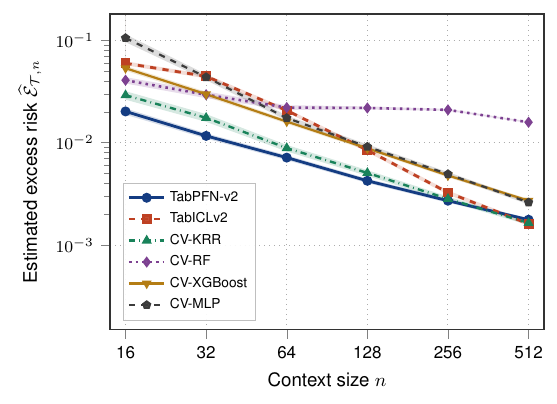}}
\caption{Estimated excess risks $\widehat{\mathcal E}_{\mathcal T,n}$ of frozen TabPFN-v2, TabICLv2, and four cross-validated estimators across context sizes $n$. Both axes are logarithmic. Shaded bands show $\pm 1.96$ Monte Carlo standard errors.}\label{fig:frozen-checkpoints}
\end{figure}

Figure~\ref{fig:frozen-checkpoints} reports the estimated excess risks. TabPFN-v2 achieves smaller risk than CV-RF, CV-XGBoost, and CV-MLP at all $n$ across all four models. The same holds for TabICLv2 at all $n$ in the linear model, for $n\ge32$ in both GP models, and for $n\ge128$ in the smooth model. These advantages over the three competing estimators may partly reflect the approximation errors of tree ensembles in all four models and of ReLU networks in the nonlinear models, together with finite-sample estimation error from fitting on $D_n$ alone.

By contrast, CV-Ridge in the linear model and CV-KRR in the GP models achieve smaller risk than both frozen models at all $n$, except against TabPFN-v2 at $n=16$ when $\ell=1.0$. Their smaller risks may arise because ridge regression and KRR recover $m_{\mathcal T,n}$ at their oracle parameters, leaving only finite-sample estimation error. This error may decrease with $n$, while the frozen models remain subject to implementation error and prior mismatch. In the smooth model, TabPFN-v2 has smaller risk than CV-KRR for $n\le128$, whereas both frozen models and CV-KRR perform similarly for $n\ge256$. Here KRR no longer recovers $m_{\mathcal T,n}$ at fixed hyperparameters, which may explain the gap at smaller $n$.

\subsection[Gaussian Linear Regression]{Gaussian Linear Regression}\label{sec:linear-experiments}
In this subsection, we examine the risk comparisons of Section~\ref{sec:gaussian-linear} under the five-dimensional Gaussian linear model of Section~\ref{sec:experimental-setup}.

\begin{figure}[t]
\centering
\subfloat[Linear estimators and TFMs]{%
  \includegraphics[width=0.485\textwidth]{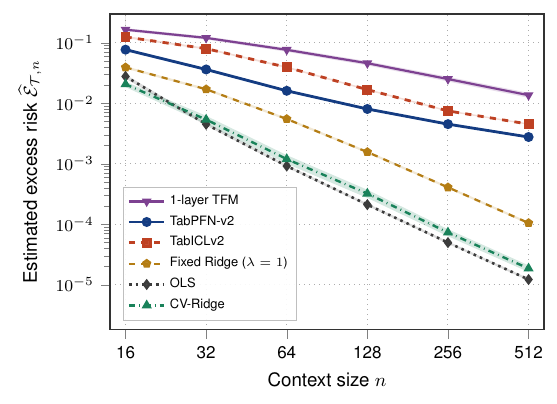}}\hfill
\subfloat[Piecewise-constant predictors and TFMs]{%
  \includegraphics[width=0.485\textwidth]{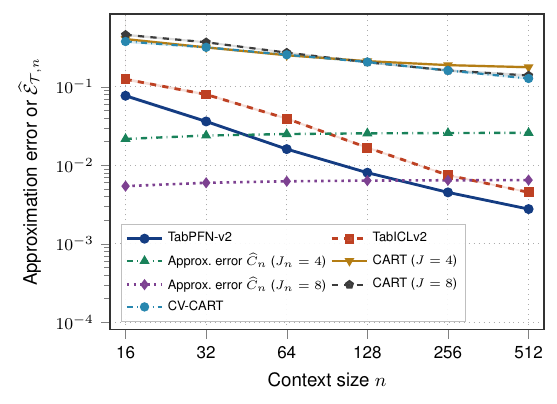}}\\[6pt]
\subfloat[Tree predictors vs.\ TFMs ($n=64$)]{%
  \includegraphics[width=0.485\textwidth]{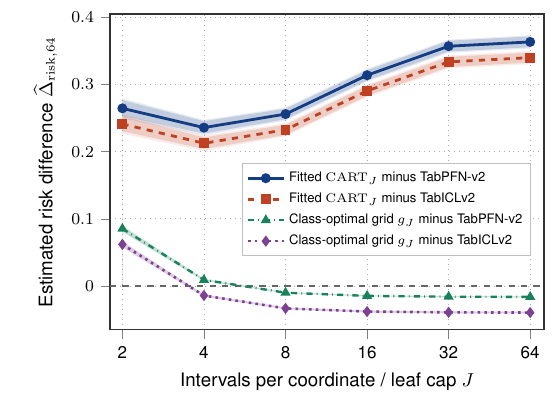}}\hfill
\subfloat[OLS vs.\ posterior means under prior mismatch]{%
  \includegraphics[width=0.485\textwidth]{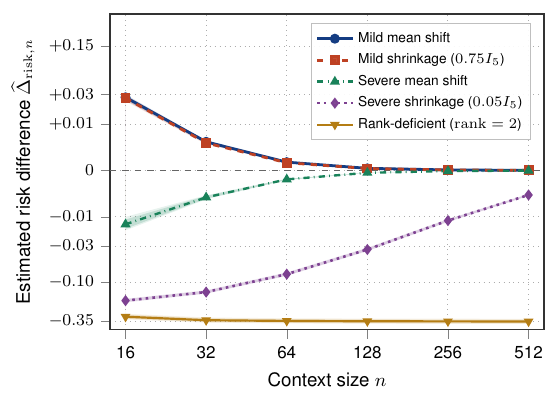}}
\caption{Risk comparisons in five-dimensional Gaussian linear regression. Shading indicates $\pm 1.96$ standard errors in~(a) and~(b) and $95\%$ pointwise (dark) and simultaneous (light) bootstrap bands in~(c) and~(d). Panel~(d) uses a signed \mbox{logarithmic vertical scale}.}\label{fig:linear-risk}
\end{figure}

\paragraph{Comparisons with linear estimators.}
Figure~\ref{fig:linear-risk}(a) plots the estimated excess risks of three linear estimators and three TFMs: OLS, ridge regression with fixed $\lambda=1$, and CV-Ridge, alongside TabPFN-v2, TabICLv2, and the population-optimal single-layer linear self-attention predictor $\widehat m_{\theta_n^\star,n}$ of Section~\ref{sec:linear-exact-comparisons}. At all $n$, the three linear estimators have the smallest excess risks, $\widehat m_{\theta_n^\star,n}$ has the largest, and TabPFN-v2 and TabICLv2 lie in between. As $n$ increases, the excess risks of the linear estimators decrease approximately as $n^{-2}$, whereas those of the TFMs decrease more slowly; in particular, that of $\widehat m_{\theta_n^\star,n}$ decreases approximately as $n^{-1}$, consistent with Section~\ref{sec:linear-exact-comparisons}.

\paragraph{Comparisons with piecewise-constant predictors.}
Unlike linear predictors, the piecewise-constant class $\mathcal F_{\mathrm{tree},n}$ in~\eqref{eq:rect-piecewise-class} has positive approximation error. Figure~\ref{fig:linear-risk}(b) plots Monte Carlo estimates $\widehat C_n(\mathcal F_{\mathrm{tree},n})$ from Proposition~\ref{prop:linear-tree-gap} for $J_n=4$ and $8$, alongside the estimated excess risks of classification and regression trees \citep[CART;][]{Breiman1984CART} with at most four or eight leaves, cross-validated CART (CV-CART), TabPFN-v2, and TabICLv2. Consistent with Section~\ref{sec:linear-exact-comparisons}, $\widehat C_n(\mathcal F_{\mathrm{tree},n})$ increases slightly with $n$ for both $J_n$. The excess risks of the fitted trees decrease with $n$ but remain well above both approximation-error estimates. By contrast, TabPFN-v2 and TabICLv2 achieve smaller excess risk than the fitted trees at all $n$; their excess risks initially exceed both $\widehat C_n(\mathcal F_{\mathrm{tree},n})$ values, but fall below both once $n\ge256$ and $n=512$, respectively.

At $n=64$, Figure~\ref{fig:linear-risk}(c) illustrates the two comparisons in Table~\ref{tab:two-by-two} by plotting estimated risk differences $\widehat\Delta_{\mathrm{risk},64}$ for TabPFN-v2 and TabICLv2, where positive values favor the TFM. Relative to fitted CART with at most $J$ leaves ($\mathrm{CART}_J$), these differences remain positive for both models across $J\in\{2,4,8,16,32,64\}$ and increase for $J\ge8$. For the uniform class comparison, we evaluate the regular-grid midpoint predictor $g_J\in\mathcal F_{\mathrm{tree},64}$ ($J$ intervals per coordinate), which has zero estimation error and attains $C_{64}(\mathcal F_{\mathrm{tree},64})$ by Proposition~\ref{prop:linear-tree-gap}. The resulting risk differences are positive at $J\le4$ for TabPFN-v2 and $J=2$ for TabICLv2, and negative for larger $J$. Thus, at larger $J$, the advantage of both TFMs over $\mathrm{CART}_J$ stems from estimation error rather than class approximation error.

\paragraph{Prior mismatch.}
Consider five misspecified priors $\Pi$ with $\beta\sim N_5(\mu_\Pi,\Sigma_\Pi)$:
\begin{itemize}[leftmargin=*]
\item \emph{Prior-mean mismatch:} $\Sigma_\Pi=I_5$ with mild shift $\mu_\Pi=0.5\mathbf 1_5$ or severe shift $\mu_\Pi=(1.5,-1.5,1.5,-1.5,0)^\top$.
\item \emph{Full-rank covariance mismatch:} $\mu_\Pi=0$ with mild shrinkage $\Sigma_\Pi=0.75I_5$ or severe shrinkage $\Sigma_\Pi=0.05I_5$.
\item \emph{Rank-deficient covariance:} $\mu_\Pi=0$ and $\Sigma_\Pi=\operatorname{diag}(1,1,0,0,0)$.
\end{itemize}
Since each prior yields a closed-form posterior mean $m_{\Pi,n}$, we evaluate it directly with $\varepsilon_{\mathrm{impl},n}=0$. Figure~\ref{fig:linear-risk}(d) plots estimated risk differences $\widehat\Delta_{\mathrm{risk},n}(\widehat f_{\mathrm{OLS},n},\allowbreak m_{\Pi,n})$, where positive values favor $m_{\Pi,n}$. Under mild mean shift or shrinkage, these differences are positive at every $n$, whereas under severe mean shift or shrinkage they are negative, especially for $\Sigma_\Pi=0.05I_5$. Consistent with Section~\ref{sec:linear-convergence-mismatch}, for the full-rank priors, the absolute differences decrease toward zero with $n$, since the sample term $\sigma^{-2}\mathbf X^\top\mathbf X$ increasingly dominates the fixed prior terms. Under the rank-deficient prior, by contrast, the last three coefficients of $m_{\Pi,n}$ are zero, and the risk difference remains negative without approaching zero.

\subsection[Gaussian Process Regression]{Gaussian Process Regression}\label{sec:gp-calibration}
In this subsection, we examine the risk comparisons of Section~\ref{sec:bayesian-gp} under the GP model at context size $n=64$. Unless otherwise specified, we set $d=5$ and $\ell=1.0$.

\begin{figure}[t]
\centering
\subfloat[Bounds, CART, and TFMs ($d=5,\;\ell=1.0$)]{%
  \includegraphics[width=0.485\textwidth]{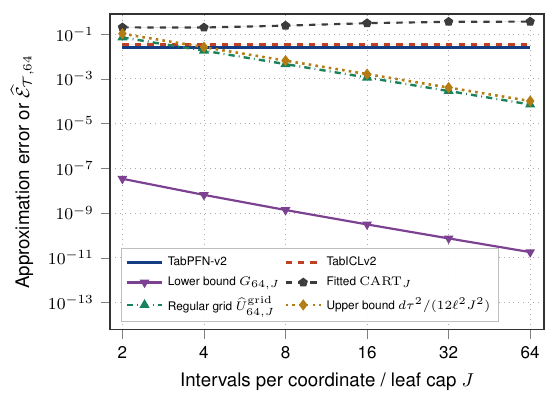}}\hfill
\subfloat[Bounds, CART, and TFMs ($d=1,\;\ell=0.5$)]{%
  \includegraphics[width=0.485\textwidth]{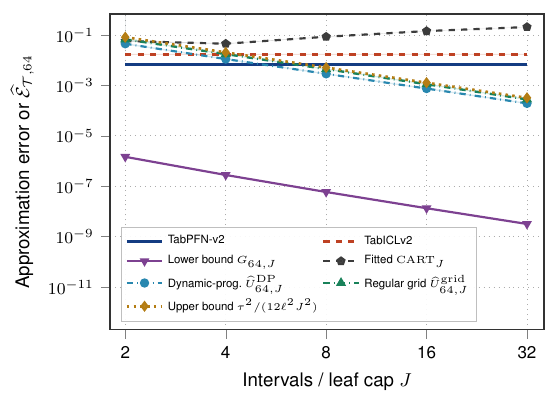}}\\[6pt]
\subfloat[Matched $m_{L,64}^\star$ across $L$ ($d=5,\;\ell=1.0$)]{%
  \includegraphics[width=0.485\textwidth]{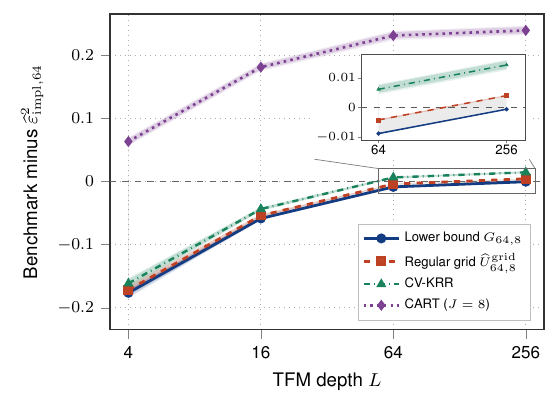}}\hfill
\subfloat[Noise-variance mismatch for $\widehat m_{\theta,64}$ ($L=64$)]{%
  \includegraphics[width=0.485\textwidth]{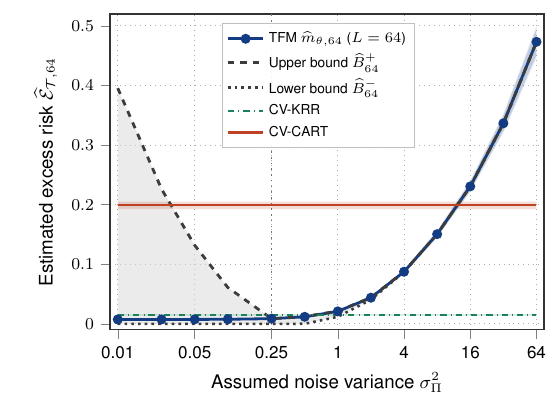}}
\caption{Risk comparisons in Gaussian process regression at $n=64$. Colored shading indicates $\pm 1.96$ standard errors in~(a) and~(b) and $95\%$ pointwise (dark) and simultaneous (light) bootstrap bands in~(c) and~(d). Gray shading spans the two bound contrasts in~(c) and $[\widehat B_{64}^-,\widehat B_{64}^+]$ in~(d). The vertical dotted line marks $\sigma^2=0.25$.}\label{fig:gp-risk}
\end{figure}

\paragraph{Comparisons with piecewise-constant predictors.}
Figure~\ref{fig:gp-risk}(a) compares the estimated excess risks of TabPFN-v2, TabICLv2, and $\mathrm{CART}_J$ across $J\in\{2,4,8,16,32,64\}$. Both TFMs achieve much smaller excess risk than $\mathrm{CART}_J$ at all $J$. For uniform comparison over $\mathcal F_{\mathrm{tree},64}$ ($J$ intervals per coordinate), $C_{64}(\mathcal F_{\mathrm{tree},64})$ has no closed form, so we bracket it by
\[
  G_{64,J}\le C_{64}(\mathcal F_{\mathrm{tree},64})\le U_{64,J}^{\mathrm{grid}}\le\frac{d\tau^2}{12\ell^2 J^2},
\]
where $G_{64,J}$ is the lower bound in Theorem~\ref{thm:gp-tree-gap} and $U_{64,J}^{\mathrm{grid}}$ is the squared $L^2(\mathcal T)$ error of approximating $m_{\mathcal T,64}$ by cell averages on the regular $J^d$ grid. All three bounds are of order $J^{-2}$; the estimate $\widehat U_{64,J}^{\mathrm{grid}}$ lies close to $d\tau^2/(12\ell^2J^2)$, whereas $G_{64,J}$ lies far below both upper bounds. The excess risks of both TFMs lie between $G_{64,J}$ and $\widehat U_{64,J}^{\mathrm{grid}}$ at $J=2$ and exceed $\widehat U_{64,J}^{\mathrm{grid}}$ for $J\ge4$. At $J=2$, these bounds leave open whether either TFM outperforms all of $\mathcal F_{\mathrm{tree},64}$; for $J\ge4$, $\mathcal F_{\mathrm{tree},64}$ contains oracle predictors with smaller estimated risk than both TFMs, although both still outperform fitted $\mathrm{CART}_J$.

Figure~\ref{fig:gp-risk}(b) considers a one-dimensional GP ($d=1,\;\ell=0.5$) across $J\in\{2,4,8,16,\allowbreak 32\}$. Here the class of trees with at most $J$ leaves coincides with $\mathcal F_{\mathrm{tree},64}$ (whereas it is a strict subset for $d>1$). Even so, both TFMs have smaller excess risk than $\mathrm{CART}_J$ at all $J$. For uniform comparison, we retain the three bounds on $C_{64}(\mathcal F_{\mathrm{tree},64})$. In one dimension, optimizing split locations on a discrete grid via dynamic programming yields a tighter upper bound $U_{64,J}^{\mathrm{DP}}\le U_{64,J}^{\mathrm{grid}}$. The excess risks of both TFMs lie between $G_{64,J}$ and $\widehat U_{64,J}^{\mathrm{DP}}$ at $J=2$, and exceed both $\widehat U_{64,J}^{\mathrm{DP}}$ and $\widehat U_{64,J}^{\mathrm{grid}}$ for $J\ge8$. At $J=4$, that of TabPFN-v2 lies below $\widehat U_{64,4}^{\mathrm{DP}}$ and that of TabICLv2 exceeds it, while both stay below $\widehat U_{64,4}^{\mathrm{grid}}$.

\paragraph{Finite-depth implementation error.}
We consider the $(L+1)$-layer kernel-attention predictor $\widehat m_{\theta,64}$ of Section~\ref{sec:gp-tree-gap}, following \citet{Cheng2024FunctionalGD} and \citet{Kang2026Posterior}. With $\tau^2=1$ and matched parameters $\theta_0=(\ell,\sigma^2)$, we have $\widehat m_{\theta_0,64}=m_{L,64}^\star$ and $\varepsilon_{\mathrm{prior},64}=0$. Its excess risk $\varepsilon_{\mathrm{impl},64}^2$ arises solely from approximating $m_{\mathcal T,64}$ at finite depth $L$. Across $L\in\{4,16,64,256\}$, we compare the estimated excess risk $\widehat\varepsilon_{\mathrm{impl},64}^2$ of $m_{L,64}^\star$ against four benchmarks: the estimated excess risks of $\mathrm{CART}_8$ and CV-KRR, the upper-bound estimate $\widehat U_{64,8}^{\mathrm{grid}}$, and the lower bound $G_{64,8}$. Figure~\ref{fig:gp-risk}(c) plots each benchmark minus $\widehat\varepsilon_{\mathrm{impl},64}^2$.

As $L$ increases, $m_{L,64}^\star$ more closely approximates $m_{\mathcal T,64}$. Its estimated excess risk is already below that of $\mathrm{CART}_8$ at $L=4$. CV-KRR provides a more competitive benchmark, as its tuning grid includes the oracle pair $(\ell,n\lambda)=(1,0.25)$ that recovers $m_{\mathcal T,64}$. The estimated excess risk of $m_{L,64}^\star$ first falls below that of CV-KRR at $L=64$. At $L=256$, $\widehat\varepsilon_{\mathrm{impl},64}^2$ also falls below $\widehat U_{64,8}^{\mathrm{grid}}$ but remains above the conservative lower bound $G_{64,8}$. Consistent with Section~\ref{sec:gp-tree-gap}, outperforming specific estimators requires much smaller depth $L$ than satisfying the sufficient condition $\varepsilon_{\mathrm{impl},64}^2<G_{64,8}$ in Theorem~\ref{thm:gp-tree-gap}.

\paragraph{Prior mismatch and error interaction.}
We now vary $\theta=(\ell_\Pi,\sigma_\Pi^2)$ for the zero-mean GP prior $\Pi$ (Section~\ref{sec:erm-gp-example}). From~\eqref{eq:two-term-decomposition},
\begin{equation}\label{eq:gp-three-term}
  \mathcal E_{\mathcal T,n}(\widehat m_{\theta,n})=\varepsilon_{\mathrm{prior},n}^2+\varepsilon_{\mathrm{impl},n}^2+\mathcal I_n,\qquad
  \mathcal I_n=2\bigl\langle\widehat m_{\theta,n}-m_{\Pi,n},\,m_{\Pi,n}-m_{\mathcal T,n}\bigr\rangle_{L^2(\mathcal T)}.
\end{equation}
By~\eqref{eq:two-term-bounds}, $\mathcal E_{\mathcal T,n}(\widehat m_{\theta,n})\in[B_n^-,B_n^+]$ with $B_n^-=(\varepsilon_{\mathrm{prior},n}-\varepsilon_{\mathrm{impl},n})_+^2$ and $B_n^+=(\varepsilon_{\mathrm{prior},n}+\varepsilon_{\mathrm{impl},n})^2$. At $L=64$ and $\ell_\Pi=1.0$, Figure~\ref{fig:gp-risk}(d) plots $\widehat{\mathcal E}_{\mathcal T,64}(\widehat m_{\theta,64})$, $[\widehat B_{64}^-,\widehat B_{64}^+]$, and the excess risks of CV-KRR and CV-CART across $\sigma_\Pi^2\in[0.01,64]$. Let $\rho_n=\mathcal I_n/(2\varepsilon_{\mathrm{impl},n}\varepsilon_{\mathrm{prior},n})$ denote the error correlation when both error norms are nonzero. Table~\ref{tab:gp-mismatch} reports the estimated decomposition~\eqref{eq:gp-three-term}, $\widehat\rho_{64}$, and risk differences at selected $\theta$.

As $\sigma_\Pi^2$ decreases below $0.25$, $\widehat B_{64}^+$ increases, yet $\widehat{\mathcal E}_{\mathcal T,64}(\widehat m_{\theta,64})$ decreases slightly and remains below the excess risk of CV-KRR. Table~\ref{tab:gp-mismatch} clarifies this contrast: both $\widehat\varepsilon_{\mathrm{prior},64}^2$ and $\widehat\varepsilon_{\mathrm{impl},64}^2$ increase, raising $\widehat B_{64}^+$, but the two errors are strongly negatively correlated ($\widehat\rho_{64}\approx-0.98$) and largely cancel rather than accumulate. At $\sigma_\Pi^2=0.01$, $\widehat{\mathcal I}_{64}$ offsets approximately $96\%$ of their sum, yielding $\widehat{\mathcal E}_{\mathcal T,64}(\widehat m_{\theta,64})=0.00742$, well below the excess risk of $m_{\Pi,64}$ ($\widehat\varepsilon_{\mathrm{prior},64}^2=0.07908$). This cancellation may arise because $\sigma_\Pi^2<\sigma^2$ weakens shrinkage in $m_{\Pi,64}$ compared with $m_{\mathcal T,64}$, whereas at depth $L=64$, $\widehat m_{\theta,64}$ applies additional shrinkage relative to $m_{\Pi,64}$.

When $\sigma_\Pi^2>0.25$, by contrast, $\widehat{\mathcal E}_{\mathcal T,64}(\widehat m_{\theta,64})$ increases with $\sigma_\Pi^2$ as $\widehat B_{64}^-$ and $\widehat B_{64}^+$ approach each other, first exceeding the excess risk of CV-KRR at $\sigma_\Pi^2=1$ and that of CV-CART at $\sigma_\Pi^2=16$. As seen in Table~\ref{tab:gp-mismatch}, $\widehat\varepsilon_{\mathrm{impl},64}^2$ decreases rapidly, whereas $\widehat\varepsilon_{\mathrm{prior},64}^2$ increases and dominates the excess risk. A plausible explanation is that a larger $\sigma_\Pi^2$ makes $m_{\Pi,64}$ easier to approximate at depth $L=64$, while shrinking $m_{\Pi,64}$ too strongly toward zero.

For length-scale mismatch at $\sigma_\Pi^2=0.25$ (Table~\ref{tab:gp-mismatch}), $\widehat\rho_{64}$ is negative at $\ell_\Pi=0.40$ and positive at $\ell_\Pi=2.00$; in both cases, the excess risk of $\widehat m_{\theta,64}$ exceeds that of CV-KRR and remains below that of CV-CART.

\begin{table}[t]
\centering\small
\setlength{\tabcolsep}{3pt}
\resizebox{\textwidth}{!}{%
\begin{tabular}{lccccccc}
\toprule
$\theta=(\ell_\Pi,\sigma_\Pi^2)$ & $\widehat\varepsilon_{\mathrm{prior},64}^2$ & $\widehat\varepsilon_{\mathrm{impl},64}^2$ & $\widehat{\mathcal I}_{64}$ & $\widehat\rho_{64}$ & $\widehat{\mathcal E}_{\mathcal T,64}$ & $\widehat\Delta_{\mathrm{risk},64}$ (CV-KRR) & $\widehat\Delta_{\mathrm{risk},64}$ (CV-CART) \\
\midrule
$(1.00,\,0.01)$ & $0.07908$ & $0.12081$ & $-0.19247$ & $-0.9846$ & $0.00742$ & $+0.0075$ {\scriptsize $(0.0006)$} & $+0.1914$ {\scriptsize $(0.0033)$} \\
$(1.00,\,0.10)$ & $0.00666$ & $0.02743$ & $-0.02639$ & $-0.9759$ & $0.00771$ & $+0.0072$ {\scriptsize $(0.0006)$} & $+0.1911$ {\scriptsize $(0.0034)$} \\
$(1.00,\,0.25)$ & $0$ & $0.00878$ & $0$ & \texttt{NA} & $0.00878$ & $+0.0061$ {\scriptsize $(0.0006)$} & $+0.1900$ {\scriptsize $(0.0033)$} \\
$(1.00,\,4.00)$ & $0.08728$ & $1.35\times10^{-7}$ & $+0.00018$ & $+0.8307$ & $0.08747$ & $-0.0726$ {\scriptsize $(0.0015)$} & $+0.1113$ {\scriptsize $(0.0024)$} \\
$(1.00,\,64.0)$ & $0.47315$ & $0.00000$ & $0.00000$ & \texttt{NA} & $0.47315$ & $-0.4582$ {\scriptsize $(0.0110)$} & $-0.2744$ {\scriptsize $(0.0103)$} \\
$(0.40,\,0.25)$ & $0.06672$ & $0.01553$ & $-0.03376$ & $-0.5244$ & $0.04849$ & $-0.0336$ {\scriptsize $(0.0012)$} & $+0.1503$ {\scriptsize $(0.0032)$} \\
$(2.00,\,0.25)$ & $0.02145$ & $0.01331$ & $+0.01678$ & $+0.4965$ & $0.05153$ & $-0.0366$ {\scriptsize $(0.0009)$} & $+0.1473$ {\scriptsize $(0.0029)$} \\
\bottomrule
\end{tabular}}
\caption{Excess risk decomposition~\eqref{eq:gp-three-term} and risk differences for $\widehat m_{\theta,64}$ ($d=5$, $\ell=1$, $n=L=64$). Standard errors in parentheses. \texttt{NA} indicates a zero or numerically \mbox{zero error norm}.}\label{tab:gp-mismatch}
\end{table}

\subsection[Smooth Nonparametric Regression]{Smooth Nonparametric Regression}\label{sec:smooth-experiments}
In this subsection, we examine the risk comparisons of Section~\ref{sec:smooth-regression} under the one-dimensional smooth non-Gaussian model of Section~\ref{sec:experimental-setup}. We compute posterior means via Gauss--Legendre quadrature over $(V,W_1,W_2)$.

\begin{figure}[t]
\centering
\subfloat[Tree and ReLU predictors vs.\ TFMs ($n=64$)]{%
  \includegraphics[width=0.485\textwidth]{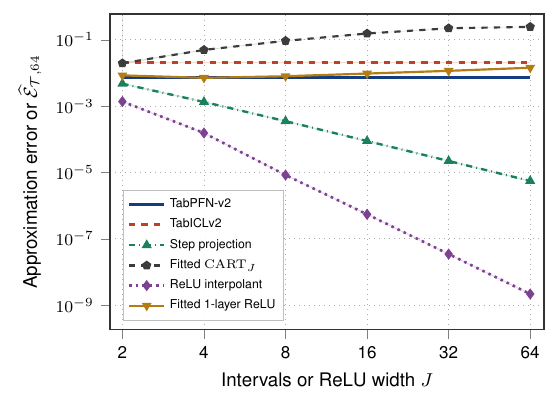}}\hfill
\subfloat[Risk differences relative to $m_{\Pi_\kappa,64}$]{%
  \includegraphics[width=0.485\textwidth]{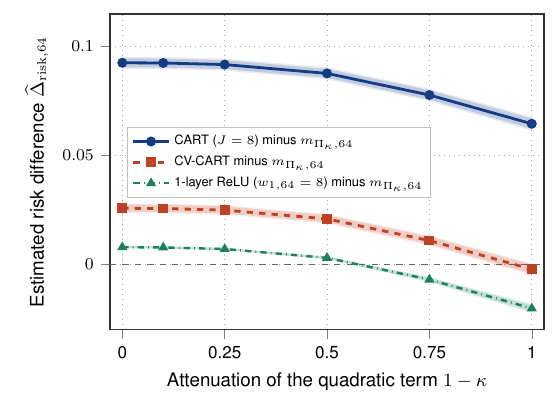}}\\[6pt]
\subfloat[Excess risk for fixed and growing $J_n$ ($\kappa=0$)]{%
  \includegraphics[width=0.485\textwidth]{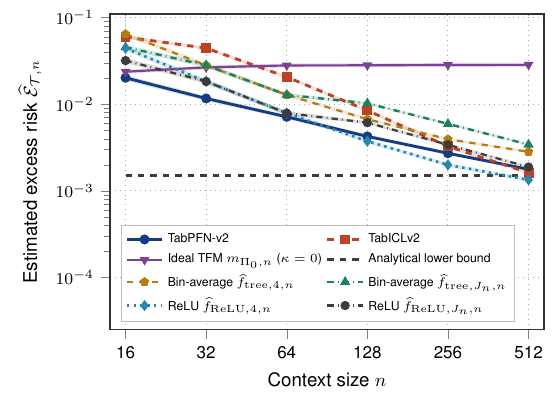}}\hfill
\subfloat[Risk differences relative to $m_{\Pi_0,n}$]{%
  \includegraphics[width=0.485\textwidth]{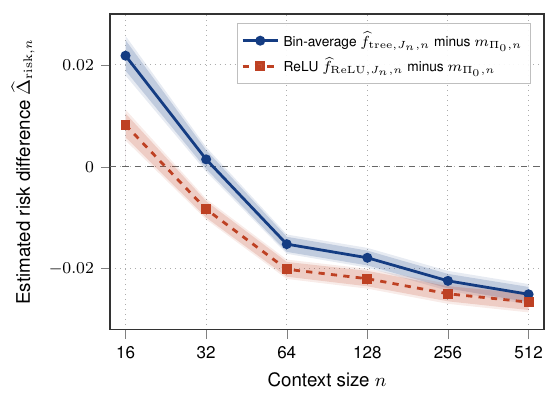}}
\caption{Risk comparisons in one-dimensional smooth non-Gaussian regression. Panel~(c) compares $J_n\equiv 4$ with $J_n=\lceil n^{1/3}\rceil$, and~(d) uses only the latter. Shading indicates $\pm 1.96$ standard errors in~(a) and~(c) and $95\%$ pointwise (dark) and simultaneous (light) bootstrap bands in~(b) and~(d).}\label{fig:smooth-risk}
\end{figure}

\paragraph{Comparisons with piecewise-constant and ReLU predictors.}
At $n=64$, Figure~\ref{fig:smooth-risk}(a) compares the estimated excess risks of TabPFN-v2, TabICLv2, $\mathrm{CART}_J$, and fitted single-hidden-layer ReLU networks across $J\in\{2,4,8,16,32,64\}$. Here $J$ is the leaf cap of $\mathrm{CART}_J$ and the width $w_{1,64}$ of the ReLU network. Relative to $\mathrm{CART}_J$, whose excess risk increases with $J$, TabPFN-v2 achieves smaller risk at all $J$ and TabICLv2 does so for $J\ge4$. The fitted ReLU network has smaller risk than $\mathrm{CART}_J$ at all $J$; its risk is minimized at $J=4$ and increases thereafter. Compared with the ReLU network, TabPFN-v2 achieves smaller risk for $J\ne4$ and slightly larger risk at $J=4$, whereas TabICLv2 has larger risk at all $J$.

For uniform comparisons, we consider two oracle predictors in $\mathcal F_{\mathrm{tree},64}$ ($J_{64}=J$) and $\mathcal F_{\mathrm{ReLU},64}$ ($L_{64}=1,\;w_{1,64}=J$): the \emph{step projection} (means of $m_{\mathcal T,64}$ on $J$ equal subintervals) and the \emph{ReLU interpolant} (continuous piecewise-affine interpolation at $0,1/J,\ldots,1$). Their squared $L^2(\mathcal T)$ errors relative to $m_{\mathcal T,64}$ provide upper bounds on $C_{64}(\mathcal F_{\mathrm{tree},64})$ and $C_{64}(\mathcal F_{\mathrm{ReLU},64})$. At all $J$, both oracle predictors have smaller excess risk than the fitted predictors and both TFMs. Their squared errors decrease approximately as $J^{-2}$ and $J^{-4}$, matching the lower-bound orders in Propositions~\ref{prop:smooth-tree-comparison} and~\ref{prop:relu-risk-comparison} ($P_{64}=J+1$).

\paragraph{Prior mismatch under coupled priors.}
Consider the prior $\Pi_\kappa$ obtained by replacing the quadratic coefficient $V$ with $\kappa V$ for $\kappa\in\{1,0.9,0.75,0.5,0.25,0\}$, which admits a coupling $(f_{\mathcal T},f_{\Pi_\kappa})$ with $\|f_{\mathcal T}-f_{\Pi_\kappa}\|_\infty\le 0.75(1-\kappa)$. At $n=64$, we compare $\mathrm{CART}_8$, CV-CART, and a fitted single-hidden-layer ReLU network ($w_{1,64}=8$) with the pretraining posterior mean $m_{\Pi_\kappa,64}$. Figure~\ref{fig:smooth-risk}(b) plots the estimated risk differences $\widehat\Delta_{\mathrm{risk},64}$ across $1-\kappa$, where positive values favor $m_{\Pi_\kappa,64}$. All three differences decrease monotonically as $1-\kappa$ increases from $0$ to $1$: the difference remains positive throughout for $\mathrm{CART}_8$, falls slightly below zero at $1-\kappa=1$ for CV-CART, and becomes negative for $1-\kappa\ge 0.75$ for the ReLU network. Here the competitors' excess risks do not depend on $\kappa$, while the squared prior-mismatch error $\varepsilon_{\mathrm{prior},64}^2$ of $m_{\Pi_\kappa,64}$ increases from zero with $1-\kappa$. As a result, each difference decreases with $1-\kappa$ and becomes negative once $\varepsilon_{\mathrm{prior},64}^2$ exceeds the competitor's excess risk (Section~\ref{sec:smooth-mismatch}).

\paragraph{Persistent prior mismatch and risk reversals across $n$.}
At $\kappa=0$, $\Pi_0$ omits the quadratic component, and $\mathcal E_{\mathcal T,n}(m_{\Pi_0,n})=\varepsilon_{\mathrm{prior},n}^2$ admits a positive analytical lower bound uniformly over $n$. Figure~\ref{fig:smooth-risk}(c) plots $\widehat{\mathcal E}_{\mathcal T,n}$ across $n\in\{16,32,64,128,256,512\}$ for three TFMs and four competing estimators, along with this lower bound for $m_{\Pi_0,n}$ (horizontal dashed line). For the three TFMs, the excess risk of $m_{\Pi_0,n}$ increases from $0.0237$ at $n=16$ to $0.0280$ at $n=64$ and changes little thereafter, while those of TabPFN-v2 and TabICLv2 decrease with $n$. For the four competing estimators, we evaluate the bin-average and ReLU estimators $\widehat f_{\mathrm{tree},J_n,n}$ and $\widehat f_{\mathrm{ReLU},J_n,n}$ of Proposition~\ref{prop:erm-smooth-examples} under growing ($J_n=\lceil n^{1/3}\rceil$) and fixed ($J_n\equiv 4$) capacity, which coincide at $n=32$ and $64$. All four excess risks decrease with $n$; under growing capacity, this decrease is consistent with the $O(n^{-2/3})$ upper bound in Proposition~\ref{prop:erm-smooth-examples}. For $n\ge 128$, the fixed-capacity estimators $\widehat f_{\mathrm{tree},4,n}$ and $\widehat f_{\mathrm{ReLU},4,n}$ achieve smaller risk than their growing-capacity counterparts, possibly because reduced variance from coarser binning outweighs the larger approximation error.

In Figure~\ref{fig:smooth-risk}(c), all four competing estimators have larger excess risk than $m_{\Pi_0,n}$ at $n=16$ but smaller risk for $n\ge64$. Figure~\ref{fig:smooth-risk}(d) plots the corresponding risk differences $\widehat\Delta_{\mathrm{risk},n}$ under growing capacity, where positive values favor $m_{\Pi_0,n}$. Both differences are positive at $n=16$ and become negative once $n\ge 32$ for $\widehat f_{\mathrm{ReLU},J_n,n}$ and $n\ge 64$ for $\widehat f_{\mathrm{tree},J_n,n}$. Plausibly, the competitors incur larger estimation error at small $n$, whereas as $n$ increases their excess risks fall below the persistent squared prior-mismatch error of $m_{\Pi_0,n}$ (Section~\ref{sec:smooth-mismatch}).
\FloatBarrier

\section[Discussion]{Discussion}\label{sec:risk-summary}
This paper compares the prediction risk of pretrained TFMs and conventional regression estimators using the deployment posterior predictive mean as a common benchmark. Relative to this benchmark, conventional estimators fitted and tuned on the context sample alone incur function-class approximation error and finite-sample estimation error. TFMs instead pretrain across tasks drawn from a prior and predict in context without task-specific fitting, but incur implementation error and prior mismatch. The relative performance of the two approaches varies across regression models and context sizes, and both theoretical and numerical results show that neither dominates uniformly.

Our analysis points to several directions for further theoretical work. First, some of our approximation lower bounds and finite-pretraining conditions are conservative, leaving room for sharper constants and rates. Second, extending our finite-pretraining guarantees beyond squared-error loss and matched context sizes to varying context sizes and negative log-likelihood loss would better reflect practical PFN pretraining. Third, some of our risk comparisons rely on specific covariate distributions, homoscedastic Gaussian errors, and fixed dimension; it remains to examine how these comparisons behave under general covariate designs, heteroscedastic or non-Gaussian noise, and growing dimension.

\section*{AI use statement}
AI tools were used to assist with searching the literature, developing and verifying mathematical arguments, writing and running code, and checking numerical results, as well as editing the text and preparing figures and submission files. The authors conceived the original ideas and methodological approach, oversaw every stage of the work, and take full responsibility for the accuracy and integrity of the manuscript.

\vskip 0.2in
\bibliography{tfm}

@book{Rasmussen2006GPML,
  author      = {Rasmussen, Carl Edward and Williams, Christopher K. I.},
  title       = {Gaussian Processes for Machine Learning},
  publisher   = {MIT Press},
  address     = {Cambridge, MA},
  year        = {2006},
  sourceurl         = {https://gaussianprocess.org/gpml/}
}

@article{Binev2005Universal,
  author = {Binev, Peter and Cohen, Albert and Dahmen, Wolfgang and DeVore, Ronald and Temlyakov, Vladimir},
  title = {Universal Algorithms for Learning Theory {Part I}: Piecewise Constant Functions},
  journal = {Journal of Machine Learning Research},
  volume = {6},
  number = {44},
  pages = {1297--1321},
  year = {2005},
  sourceurl = {https://jmlr.org/papers/v6/binev05a.html}
}

@article{Chatterjee2021Trees,
  author = {Chatterjee, Sabyasachi and Goswami, Subhajit},
  title = {Adaptive Estimation of Multivariate Piecewise Polynomials and Bounded Variation Functions by Optimal Decision Trees},
  journal = {The Annals of Statistics},
  volume = {49},
  number = {5},
  pages = {2531--2551},
  year = {2021},
  sourcedoi = {10.1214/20-AOS2045}
}

@article{Stone1982Optimal,
  author      = {Stone, Charles J.},
  title       = {Optimal Global Rates of Convergence for Nonparametric Regression},
  journal     = {The Annals of Statistics},
  volume      = {10},
  number      = {4},
  pages       = {1040--1053},
  year        = {1982},
  sourcedoi         = {10.1214/aos/1176345969}
}

@article{Scornet2015Consistency,
  author      = {Scornet, Erwan and Biau, G{\'e}rard and Vert, Jean-Philippe},
  title       = {Consistency of random forests},
  journal     = {The Annals of Statistics},
  volume      = {43},
  number      = {4},
  pages       = {1716--1741},
  year        = {2015},
  sourcedoi         = {10.1214/15-AOS1321}
}

@article{Friedman2001GradientBoosting,
  author      = {Friedman, Jerome H.},
  title       = {Greedy function approximation: A gradient boosting machine},
  journal     = {The Annals of Statistics},
  volume      = {29},
  number      = {5},
  pages       = {1189--1232},
  year        = {2001},
  sourcedoi         = {10.1214/aos/1013203451}
}

@article{SchmidtHieber2020Regression,
  author      = {Schmidt-Hieber, Johannes},
  title       = {Nonparametric regression using deep neural networks with {ReLU} activation function},
  journal     = {The Annals of Statistics},
  volume      = {48},
  number      = {4},
  pages       = {1875--1897},
  year        = {2020},
  sourcedoi         = {10.1214/19-AOS1875}
}

@inproceedings{Mueller2022Bayesian,
  author      = {M{\"u}ller, Samuel and Hollmann, Noah and Pineda Arango, Sebastian and Grabocka, Josif and Hutter, Frank},
  title       = {Transformers Can Do {Bayesian} Inference},
  booktitle   = {International Conference on Learning Representations},
  year        = {2022},
  sourceurl         = {https://openreview.net/forum?id=KSugKcbNf9}
}

@article{Hollmann2025TabPFN,
  author      = {Hollmann, Noah and M{\"u}ller, Samuel and Purucker, Lennart and Krishnakumar, Arjun and K{\"o}rfer, Max and Hoo, Shi Bin and Schirrmeister, Robin Tibor and Hutter, Frank},
  title       = {Accurate predictions on small data with a tabular foundation model},
  journal     = {Nature},
  volume      = {637},
  number      = {8045},
  pages       = {319--326},
  year        = {2025},
  sourcedoi         = {10.1038/s41586-024-08328-6}
}

@inproceedings{Qu2026TabICLv2,
  author      = {Qu, Jingang and Holzm{\"u}ller, David and Varoquaux, Ga{\"e}l and Le Morvan, Marine},
  title       = {{TabICLv2}: A better, faster, scalable, and open tabular foundation model},
  booktitle   = {Proceedings of the 43rd International Conference on Machine Learning},
  series      = {Proceedings of Machine Learning Research},
  volume      = {306},
  pages       = {102477--102555},
  publisher   = {PMLR},
  year        = {2026},
  sourceurl         = {https://proceedings.mlr.press/v306/qu26a.html}
}

@article{Borisov2024Survey,
  author      = {Borisov, Vadim and Leemann, Tobias and Se{\ss}ler, Kathrin and Haug, Johannes and Pawelczyk, Martin and Kasneci, Gjergji},
  title       = {Deep neural networks and tabular data: A survey},
  journal     = {IEEE Transactions on Neural Networks and Learning Systems},
  volume      = {35},
  number      = {6},
  pages       = {7499--7519},
  year        = {2024},
  sourcedoi         = {10.1109/TNNLS.2022.3229161}
}

@inproceedings{Gorishniy2025TabM,
  author      = {Gorishniy, Yury and Kotelnikov, Akim and Babenko, Artem},
  title       = {{TabM}: Advancing tabular deep learning with parameter-efficient ensembling},
  booktitle   = {International Conference on Learning Representations},
  year        = {2025},
  sourceurl         = {https://openreview.net/forum?id=Sd4wYYOhmY}
}

@inproceedings{Erickson2025TabArena,
  author      = {Erickson, Nick and Purucker, Lennart and Tschalzev, Andrej and Holzm{\"u}ller, David and Mutalik Desai, Prateek and Salinas, David and Hutter, Frank},
  title       = {{TabArena}: A living benchmark for machine learning on tabular data},
  booktitle   = {Advances in Neural Information Processing Systems},
  volume      = {38},
  pages       = {17285--17350},
  year        = {2025},
  sourceurl         = {https://proceedings.neurips.cc/paper_files/paper/2025/hash/1697e3fb412da11dc9488249f9e7bbc9-Abstract-Datasets_and_Benchmarks_Track.html}
}

@inproceedings{Nagler2023StatPFN,
  author      = {Nagler, Thomas},
  title       = {Statistical Foundations of Prior-Data Fitted Networks},
  booktitle   = {Proceedings of the 40th International Conference on Machine Learning},
  series      = {Proceedings of Machine Learning Research},
  volume      = {202},
  pages       = {25660--25676},
  publisher   = {PMLR},
  year        = {2023},
  sourceurl         = {https://proceedings.mlr.press/v202/nagler23a.html}
}

@article{Breiman2001RandomForests,
  author      = {Breiman, Leo},
  title       = {Random forests},
  journal     = {Machine Learning},
  volume      = {45},
  number      = {1},
  pages       = {5--32},
  publisher   = {Springer},
  year        = {2001},
  sourcedoi         = {10.1023/A:1010933404324}
}

@inproceedings{Chen2016XGBoost,
  author      = {Chen, Tianqi and Guestrin, Carlos},
  title       = {{XGBoost}: A Scalable Tree Boosting System},
  booktitle   = {Proceedings of the 22nd ACM SIGKDD International Conference on Knowledge Discovery and Data Mining},
  pages       = {785--794},
  publisher   = {ACM},
  year        = {2016},
  sourcedoi         = {10.1145/2939672.2939785}
}

@inproceedings{Kim2024MinimaxICL,
  author = {Kim, Juno and Nakamaki, Tai and Suzuki, Taiji},
  title = {Transformers are Minimax Optimal Nonparametric In-Context Learners},
  booktitle = {Advances in Neural Information Processing Systems},
  volume = {37},
  pages  = {106667--106713},
  year = {2024},
  sourcedoi = {10.52202/079017-3387},
  sourceurl = {https://proceedings.neurips.cc/paper_files/paper/2024/hash/c11daad0a48ea5f3c5c6390c7b060720-Abstract-Conference.html}
}

@inproceedings{Ma2026Adaptivity,
  author = {Ma, Tianyi and Wang, Tengyao and Samworth, Richard J.},
  title = {Optimal In-context Adaptivity and Distributional Robustness of Transformers},
  booktitle = {Advances in Neural Information Processing Systems},
  year = {2026},
  note = {To appear},
  sourceurl = {https://arxiv.org/abs/2510.23254}
}

@inproceedings{Ching2026EfficientICL,
  author = {Ching, Michelle and Popescu, Ioana and Smith, Nico and Ma, Tianyi and Underwood, William G. and Samworth, Richard J.},
  title = {Efficient and Minimax Optimal In-context Nonparametric Regression with Transformers},
  booktitle = {Proceedings of the 43rd International Conference on Machine Learning},
  series = {Proceedings of Machine Learning Research},
  volume = {306},
  pages = {19581--19610},
  publisher = {PMLR},
  year = {2026},
  sourceurl = {https://proceedings.mlr.press/v306/ching26a.html}
}

@inproceedings{Kang2026Posterior,
 author={Kang, Gyeonghun and Lee, Changwoo J. and Cheng, Xiang},
 title={Transformers Can Learn Posterior Predictive Distributions In-Context},
 booktitle={Proceedings of the 43rd International Conference on Machine Learning},
 series={Proceedings of Machine Learning Research},
 volume={306},
 pages={55565--55596},
 publisher={PMLR},
 year={2026},
 sourceurl={https://proceedings.mlr.press/v306/kang26h.html}
}

@misc{Hulskamp2026Amortize,
  author = {H{\"u}lskamp, Manuel and Kobialka, Julius and Sommer, Emanuel and Nagler, Thomas and R{\"u}gamer, David},
  title = {How Well Do Prior-Data Fitted Networks Amortize {Bayesian} Inference?},
  year = {2026},
  howpublished = {{arXiv} preprint {arXiv}:2610.13764},
  sourceurl = {https://arxiv.org/abs/2610.13764v2}
}

@InProceedings{Safran2017DepthWidth,
  author = {Itay Safran and Ohad Shamir},
  title = {Depth-Width Tradeoffs in Approximating Natural Functions with Neural Networks},
  booktitle = {Proceedings of the 34th International Conference on Machine Learning},
  series = {Proceedings of Machine Learning Research},
  volume = {70}, pages = {2979--2987}, year = {2017}, publisher = {PMLR},
  sourceurl = {https://proceedings.mlr.press/v70/safran17a.html}
}

@article{Yarotsky2017ErrorBounds,
  author = {Dmitry Yarotsky},
  title = {Error bounds for approximations with deep {ReLU} networks},
  journal = {Neural Networks}, volume = {94}, pages = {103--114}, year = {2017},
  sourcedoi = {10.1016/j.neunet.2017.07.002},
  sourceurl = {https://arxiv.org/abs/1610.01145}
}

@inproceedings{Bai2023Statisticians,
  author = {Bai, Yu and Chen, Fan and Wang, Huan and Xiong, Caiming and Mei, Song},
  title = {Transformers as Statisticians: Provable In-Context Learning with In-Context Algorithm Selection},
  booktitle = {Advances in Neural Information Processing Systems},
  volume = {36},
  pages  = {57125--57211},
  year = {2023},
  sourceurl = {https://proceedings.neurips.cc/paper_files/paper/2023/file/b2e63e36c57e153b9015fece2352a9f9-Paper-Conference.pdf}
}

@article{Zhang2024LinearICL,
  author = {Zhang, Ruiqi and Frei, Spencer and Bartlett, Peter L.},
  title = {Trained Transformers Learn Linear Models In-Context},
  journal = {Journal of Machine Learning Research},
  volume = {25},
  number = {49},
  pages = {1--55},
  year = {2024},
  sourceurl = {https://jmlr.org/papers/v25/23-1042.html}
}

@inproceedings{Wu2024PretrainingTasks,
  author = {Wu, Jingfeng and Zou, Difan and Chen, Zixiang and Braverman, Vladimir and Gu, Quanquan and Bartlett, Peter L.},
  title = {How Many Pretraining Tasks Are Needed for In-Context Learning of Linear Regression?},
  booktitle = {International Conference on Learning Representations},
  year = {2024},
  sourceurl = {https://arxiv.org/abs/2310.08391}
}

@inproceedings{Cheng2024FunctionalGD,
  author = {Cheng, Xiang and Chen, Yuxin and Sra, Suvrit},
  title = {Transformers Implement Functional Gradient Descent to Learn Non-Linear Functions In Context},
  booktitle = {Proceedings of the 41st International Conference on Machine Learning},
  series = {Proceedings of Machine Learning Research},
  volume = {235},
  pages = {8002--8037},
  publisher = {PMLR},
  year = {2024},
  sourceurl = {https://arxiv.org/abs/2312.06528}
}

@article{Hoerl1970Ridge,
  author  = {Hoerl, Arthur E. and Kennard, Robert W.},
  title   = {Ridge Regression: Biased Estimation for Nonorthogonal Problems},
  journal = {Technometrics},
  volume  = {12},
  number  = {1},
  pages   = {55--67},
  year    = {1970},
  sourcedoi     = {10.1080/00401706.1970.10488634}
}

@book{Wahba1990Spline,
  author    = {Wahba, Grace},
  title     = {Spline Models for Observational Data},
  series    = {CBMS-NSF Regional Conference Series in Applied Mathematics},
  volume    = {59},
  publisher = {SIAM},
  address   = {Philadelphia, PA},
  year      = {1990},
  sourcedoi       = {10.1137/1.9781611970128}
}

@inproceedings{Xie2022ImplicitBayes,
  author    = {Xie, Sang Michael and Raghunathan, Aditi and Liang, Percy and Ma, Tengyu},
  title     = {An Explanation of In-Context Learning as Implicit {Bayesian} Inference},
  booktitle = {International Conference on Learning Representations},
  year      = {2022},
  sourceurl       = {https://openreview.net/forum?id=RdJVFCHjUMI}
}

@inproceedings{Garg2022WhatCan,
  author    = {Garg, Shivam and Tsipras, Dimitris and Liang, Percy and Valiant, Gregory},
  title     = {What Can Transformers Learn In-Context? {A} Case Study of Simple Function Classes},
  booktitle = {Advances in Neural Information Processing Systems},
  volume    = {35},
  pages     = {30583--30598},
  year      = {2022},
  sourceurl       = {https://arxiv.org/abs/2208.01066}
}

@inproceedings{Akyurek2023WhatLearning,
  author    = {Aky{\"u}rek, Ekin and Schuurmans, Dale and Andreas, Jacob and Ma, Tengyu and Zhou, Denny},
  title     = {What Learning Algorithm Is In-Context Learning? {I}nvestigations with Linear Models},
  booktitle = {International Conference on Learning Representations},
  year      = {2023},
  sourceurl       = {https://openreview.net/forum?id=0g0X4H8yN4I}
}

@inproceedings{vonOswald2023Transformers,
  author    = {von Oswald, Johannes and Niklasson, Eyvind and Randazzo, Ettore and Sacramento, Jo{\~a}o and Mordvintsev, Alexander and Zhmoginov, Andrey and Vladymyrov, Max},
  title     = {Transformers Learn In-Context by Gradient Descent},
  booktitle = {Proceedings of the 40th International Conference on Machine Learning},
  series    = {Proceedings of Machine Learning Research},
  volume    = {202},
  pages     = {35151--35174},
  publisher = {PMLR},
  year      = {2023},
  sourceurl       = {https://proceedings.mlr.press/v202/von-oswald23a.html}
}

@inproceedings{Li2023TransformersAlgorithms,
  author    = {Li, Yingcong and Ildiz, Muhammed Emrullah and Papailiopoulos, Dimitris and Oymak, Samet},
  title     = {Transformers as Algorithms: Generalization and Stability in In-Context Learning},
  booktitle = {Proceedings of the 40th International Conference on Machine Learning},
  series    = {Proceedings of Machine Learning Research},
  volume    = {202},
  pages     = {19565--19594},
  publisher = {PMLR},
  year      = {2023},
  sourceurl       = {https://proceedings.mlr.press/v202/li23l.html}
}

@inproceedings{Ahn2023Preconditioned,
  author    = {Ahn, Kwangjun and Cheng, Xiang and Daneshmand, Hadi and Sra, Suvrit},
  title     = {Transformers Learn to Implement Preconditioned Gradient Descent for In-Context Learning},
  booktitle = {Advances in Neural Information Processing Systems},
  volume    = {36},
  pages     = {45614--45650},
  year      = {2023},
  sourceurl       = {https://arxiv.org/abs/2306.00297}
}

@inproceedings{Mahankali2024OneStep,
  author    = {Mahankali, Arvind and Hashimoto, Tatsunori B. and Ma, Tengyu},
  title     = {One Step of Gradient Descent Is Provably the Optimal In-Context Learner with One Layer of Linear Self-Attention},
  booktitle = {International Conference on Learning Representations},
  year      = {2024},
  sourceurl       = {https://openreview.net/forum?id=8p3fu56lKc}
}

@inproceedings{Jeon2024InfoTheoreticICL,
  author    = {Jeon, Hong Jun and Lee, Jason D. and Lei, Qi and Van Roy, Benjamin},
  title     = {An Information-Theoretic Analysis of In-Context Learning},
  booktitle = {Proceedings of the 41st International Conference on Machine Learning},
  series    = {Proceedings of Machine Learning Research},
  volume    = {235},
  pages     = {21522--21554},
  publisher = {PMLR},
  year      = {2024},
  sourceurl       = {https://proceedings.mlr.press/v235/jeon24a.html}
}

@inproceedings{Guo2024Representations,
  author    = {Guo, Tianyu and Hu, Wei and Mei, Song and Wang, Huan and Xiong, Caiming and Savarese, Silvio and Bai, Yu},
  title     = {How Do Transformers Learn In-Context Beyond Simple Functions? {A} Case Study on Learning with Representations},
  booktitle = {International Conference on Learning Representations},
  year      = {2024},
  sourceurl       = {https://arxiv.org/abs/2310.10616}
}

@article{Lu2025AsymptoticICL,
  author    = {Lu, Yue M. and Letey, Mary and Zavatone-Veth, Jacob A. and Maiti, Anindita and Pehlevan, Cengiz},
  title     = {Asymptotic theory of in-context learning by linear attention},
  journal   = {Proceedings of the National Academy of Sciences},
  volume    = {122},
  number    = {28},
  pages     = {e2502599122},
  year      = {2025},
  sourcedoi       = {10.1073/pnas.2502599122}
}

@book{Breiman1984CART,
  author      = {Breiman, Leo and Friedman, Jerome H. and Olshen, Richard A. and Stone, Charles J.},
  title       = {Classification and Regression Trees},
  publisher   = {Wadsworth},
  address     = {Belmont, CA},
  year        = {1984}
}
\end{document}